\documentclass{article}
 
\usepackage[dblblindworkshop,final]{neurips_2026}
\workshoptitle{Grounded User Simulation for Model Evaluation and Training (UserSim)}
 
\usepackage[utf8]{inputenc}
\usepackage[T1]{fontenc}
\usepackage{hyperref}
\usepackage{url}
\usepackage{booktabs}
\usepackage{amsfonts}
\usepackage{amsmath}
\usepackage{amssymb}
\usepackage{nicefrac}
\usepackage{microtype}
\usepackage{xcolor}
\usepackage{graphicx}
\usepackage{tabularx}
\usepackage{tikz}
\usepackage{float}
\usepackage{placeins}
\usetikzlibrary{arrows.meta,positioning,calc}
 
\newcolumntype{Y}{>{\raggedright\arraybackslash}X}
 
\title{A Common Decomposition of Errors\\ in User Simulation}
 
\author{%
  Doruk Okur \quad Furkan Pala \quad Cem Pehlivan \quad Abdulsamet Alan \\
  \textbf{Eren Ekrem Kallıkçı \quad Baran Ataş \quad Ömer Veysel Çağatan}\thanks{Corresponding author: \texttt{omer.veysel@talp.ai}} \\
  talp 
}

\begin{document}
 
\maketitle
 
\begin{abstract}
Simulated users are increasingly used to evaluate and train interactive systems. Their trustworthiness is usually reported as a single ``human-likeness'' or fidelity score. We argue that this number aggregates several distinct failure modes that different subcommunities already study separately (persona controllability, population representativeness, behavioral realism, judge reliability, and sample coverage) under different names and with non-comparable metrics. We offer a common decomposition, running from a latent persona to a constructed representation to the human and LLM behavioral distributions and finally to a measurement, under which these scattered problems become facets of one pipeline. Mapping recent findings onto this decomposition, we find that their reported failures correspond to different terms, and that a single aggregate score cannot say which term is responsible for a poor result, since the terms are separable only by targeted intervention and not from a scalar. Fidelity should therefore be reported per axis, and kept distinct from downstream predictive validity. The result is a reporting card, one row per axis, that records what to report, what evidence establishes it, and what claim that evidence licenses---so a study can state which failures it has ruled out, and which it has not.
\end{abstract}
 
\section{Introduction}
\label{sec:intro}
 
LLM-based simulators are now used in place of human users across a growing range of settings: they drive agentic tool-use benchmarks \citep{yao2024tau,qian2025userbench}, open-ended social simulation \citep{park2023generative,zhou2024sotopia}, and the evaluation of dialogue \citep{schatzmann2006survey,sun2021simulating}, conversational search \citep{sekulic2022evaluating,zhang2024usimagent}, and recommender systems \citep{zhang2020evaluating,yoon2024evaluating}; see \citet{balog2025user} for a survey. Whenever such a simulator is used, we need to know how far to trust it, and that trust is typically reported as a single fidelity or human-likeness score \citep{pietquin2013survey,meshi2026convapparel,zhou2026sim2real}. But that one number hides several distinct problems: it conflates the representation of a user, the realization of behavior from that representation, and the measurement of whether the resulting behavior is faithful to humans.
 
These problems are not unknown; they are actively studied, but in different places. Robustness of a measurement to the choice of user model \citep{seshadri2026lost}, fairness across dialects and populations \citep{hofmann2024dialect,seshadri2026lost}, the ``realism gap'' in conversational recommenders \citep{meshi2026convapparel}, the reliability of LLM judges \citep{zheng2023judging,wang2023fair}, and the coverage of the evaluation data \citep{pietquin2013survey,hu2026simbench} are each investigated by largely separate communities, under separate terminology, with metrics that do not compare. The problem is therefore one of aggregation: a single end-to-end fidelity score sums over these axes, so a low score is uninformative about which axis failed and a high score can hide a failure on one axis behind success on another. Formal treatments of simulation exist, but they ask a different question---what a simulator should optimize \citep{balog2024user,bernard2024towards}---rather than where a reported score goes wrong. That is the question we take up, and answering it lets findings from otherwise separate communities be stated in the same terms.
 
% [CR] softened "confirms the axes move independently" (Reviewer RmaT: generalization not isolated)
We address this with a common decomposition of the simulation pipeline, running from a latent persona to a constructed representation to the human and LLM behavioral distributions and finally to a measurement. Its central object is \emph{behavioral distribution matching}: given a representation of a persona, an LLM-based simulator should induce the same behavioral distribution as humans conditioned on that persona. Seen this way, the failures reported by different communities turn out to be failures at different stages of one process---stages that can fail independently, and can even offset one another. What matters is what this structure implies: a fidelity score reflects the whole pipeline, not the simulator alone, so a single number cannot tell you which stage a poor result came from. We give this a practical form as a reporting card, one row per stage, whose last column says what each piece of evidence actually supports, and we probe it with a preregistered survey-wave study in which the representation, realization, and measurement axes move independently under targeted interventions. We believe this offers a systematic way to locate where a simulation-based evaluation fails, rather than reducing a simulator to a single number: fidelity is reported stage by stage, so that a study makes clear which failures it has ruled out and which it has not.
 
\section{Personas and Their Representations}
\label{sec:personas}
 
We distinguish the notion of a persona from the human who instantiates it. A \emph{persona} is an abstract latent variable $p$ drawn from some population distribution, $p \sim P_{\mathrm{persona}}(p)$; it is the underlying behavioral state we imagine a user to have, not the person themselves. A human carrying persona $p$ produces behavior $a$ with individual-level variation that the persona does not fix; since our object is population-level behavior, we marginalize that variation and work throughout with the persona-conditional $P_H(a \mid p)$. The key point is that $p$ is never observed directly: we only ever see the actions $a$ it gives rise to.
 
Since $p$ cannot be accessed directly, researchers construct an accessible representation in its place. It serves a second purpose too: an LLM cannot be conditioned on $p$ itself, only on a description it can consume, which makes the representation the sole channel through which a persona reaches the simulator. This may contain demographic characteristics, questionnaire responses, personality measures, preferences, or other observable characteristics \citep{zhang2018personalizing,argyle2023out,santurkar2023whose,park2024thousand}. How much of behavior such a representation captures is an empirical matter and is often modest: typical persona variables explain a small fraction of the variance in subjective annotation \citep{hu2024persona}, and the form of the description itself, a demographic list versus a naturalistic backstory, measurably changes how well the induced behavior matches a reference population \citep{moon2024anthology}.
 
The representation is not the true psychological state of the individual; it is meant to preserve what about the latent persona is relevant for behavior. We write it as $z$. The hope is that conditioning on $z$ recovers roughly the same behavior as conditioning on the true persona, $P_H(a \mid z) \approx P_H(a \mid p)$. Formally, $z$ induces a behavioral distribution by marginalizing over the personas consistent with it,
\begin{equation}
P_H(a \mid z) \;=\; \int P_H(a \mid p)\, P(p \mid z)\, \mathrm{d}p,
\label{eq:human-marginal}
\end{equation}
where $P(p \mid z)$ is the distribution of true personas that would be described by the representation $z$. The approximation is exact only when $z$ is \emph{behaviorally sufficient}, when it retains everything about $p$ that affects $a$. This is the representation axis of the decomposition.
 
\section{Human and LLM Realization}
\label{sec:realization}
 
Humans give us one realization of behavior under a representation $z$: the population produces a distribution of actions $P_H(a \mid z)$. Recovering the true $p$ may be impossible, and is not required; what matters is whether $z$ is enough to induce the behavior of interest.
 
Given the same representation $z$, the LLM induces its own behavioral distribution, $P_L(a \mid z)$. The human and LLM are thus two different realization mechanisms for the same representation, and the central simulation question is whether they agree: $P_L(a \mid z) \stackrel{?}{\approx} P_H(a \mid z)$. Simulation fidelity concerns the discrepancy between these two behavioral distributions.
 
A subtlety hides inside this comparison. A representation $z$ almost never pins down a full persona; it is a partial description, and both humans and the LLM must generalize to the characteristics $z$ leaves unspecified. For humans, those gaps are filled by the true conditional $P(p \mid z)$, the actual distribution of personas that a description $z$ picks out in the population. The LLM fills the same gaps from its own training-induced prior, which we write $P_L(p \mid z)$, and it renders behavior at a fixed persona through its own conditional $P_L(a \mid p)$ rather than the human one. We can therefore model its realization as
\begin{equation}
P_L(a \mid z) \;=\; \int P_L(a \mid p)\, P_L(p \mid z)\, \mathrm{d}p,
\label{eq:llm-marginal}
\end{equation}
which exposes two separate ways the LLM can diverge from humans. It can generalize over the unstated traits wrongly, $P_L(p \mid z) \neq P(p \mid z)$, standing in for the wrong population; or it can render a fixed, correctly specified persona wrongly, $P_L(a \mid p) \neq P_H(a \mid p)$. Neither factor is observable on its own: the LLM is conditioned on $z$ and never on $p$, so Eq.~\eqref{eq:llm-marginal} is an accounting of $P_L(a \mid z)$, the one distribution the model actually induces, not a description of how it computes it. Fidelity requires both to hold, so an LLM can be perfectly consistent with the supplied description and still wrong about the population it stands for: if its prior is stereotyped, mode-collapsed, or skewed toward the demographics over-represented in its training data, it will confidently fill the gaps with the wrong people, a failure mode now documented across opinion simulation, survey replication, identity portrayal, persona-assigned reasoning, and dialect \citep{santurkar2023whose,bisbee2024synthetic,wang2025misportray,gupta2024bias,hofmann2024dialect}. Alignment training compounds the risk: its mode-seeking objective measurably suppresses exactly the response plurality that real populations exhibit \citep{sorensen2024pluralistic,hu2026simbench}. This term is specific to simulators that carry their own prior. For a classical parametric simulator the description \emph{is} the model: its parameters are $z$, there is nothing left for the simulator to fill in, and the only persona-side error is representation \citep{schatzmann2006survey,balog2024user}. An LLM, by contrast, arrives with a prior over everything $z$ leaves unsaid, and that prior is what generalization error measures; a behaviorally sufficient $z$ is therefore required for fidelity but does not by itself guarantee it.
 
\section{Fidelity as Distribution Matching}
\label{sec:matching}
 
If the complete human and LLM behavioral distributions were observable, fidelity would simply be a distance $D$ between them,
\begin{equation}
D\bigl(P_H(\cdot \mid z),\, P_L(\cdot \mid z)\bigr),
\label{eq:fidelity}
\end{equation}
some divergence measure that is zero for a perfect simulator and grows as the two distributions diverge; which divergence is appropriate depends on the task and the action space.
 
In realistic settings neither distribution is directly available. Instead we obtain finite samples from each: a set of human behaviors $\mathcal{D}_H = \{a^H_1, \ldots, a^H_n\}$ drawn from $P_H(a \mid z)$, and a set of simulated behaviors $\mathcal{D}_L = \{a^L_1, \ldots, a^L_m\}$ drawn from $P_L(a \mid z)$. Any $D$ we actually compute is an estimate $\widehat{D}$ built from these samples.
 
This yields an important distinction: fidelity is a population-level concept, whereas a fidelity \emph{score} is an estimator of that concept. The score is therefore affected by sampling, the evaluation environment, the representation of actions, and the measurement procedure.
 
\paragraph{When direct matching is possible.}
For a small, discrete action space $\mathcal{A} = \{a_1, \ldots, a_k\}$, empirical frequencies give direct estimates $\widehat{P}_H(a \mid z)$ and $\widehat{P}_L(a \mid z)$ (simply the fraction of each dataset taking each action), and a discrepancy between them can be computed directly. This makes fidelity relatively well-defined. Survey-style opinion tasks are the canonical instance, and even there the measured alignment shifts with the steering and elicitation method, a first sign that measurement choices are not neutral \citep{santurkar2023whose,dominguez2024questioning,rottger2024compass,meister2025benchmarking}. Many user-simulation settings, however, do not have such a convenient action space.
 
\paragraph{Rich or unstructured actions.}
In conversational user simulation, an action may be an arbitrary natural-language utterance. Exact string matching is then inappropriate: semantically equivalent behaviors can take very different surface forms, while two similar-looking responses can mean different things depending on context. There is no closed-form divergence to compute over raw text. Embedding-based estimators such as MAUVE \citep{pillutla2021mauve} approximate corpus-level distributional distance, but they do not target the persona-conditional behavior at issue here, so in practice the comparison is handed to a learned scorer, typically an LLM prompted to judge, that reads the behavior and returns an evaluation.
 
It helps to keep two things separate. The \emph{measurement procedure} is whatever maps the observed behaviors to a fidelity estimate; we write it $M: \mathcal{D}_H, \mathcal{D}_L \to \widehat{D}$. Any concrete choice of $M$ is an \emph{instrument}: a direct distributional estimator, a human evaluator, or a learned scorer. We call the last of these, usually an LLM judge, a \emph{critic}. Direct estimators only work in the discrete regime above; once actions are rich, a critic becomes unavoidable, and with it the measurement axis.
 
\section{Critics as Measurement Instruments}
\label{sec:critics}
 
Because rich behavior cannot be compared by a fixed divergence, evaluation leans on a critic: a learned function, most often an LLM prompted to judge, that maps an observed behavior into an evaluative judgment. It may assess goal consistency, persona consistency, emotional state, preference consistency, factual plausibility, intent, social appropriateness, or similarity to human responses \citep[e.g., the multi-aspect judge rubrics of][]{zheng2023judging,zhou2024sotopia,samuel2024personagym}. Crucially, the critic is not the ground-truth fidelity function; it is a \emph{measurement instrument}, in exactly the sense measurement theory gives that term \citep{jacobs2021measurement,wallach2025position}.
 
We write it as a parameterized map $C(a, c, z;\, \theta) \to y$, taking a behavior $a$ (with interaction context $c$, such as the dialogue history, and representation $z$) to a judgment $y$; the parameters $\theta$ absorb everything about how the critic was built: its prompt, its model, its reference data. Applied to a simulated action we write $C(a^L, c, z)$. Because $C$ is only an instrument, its output can differ from the underlying behavioral fidelity, and that gap has to be managed explicitly along two axes.
 
\paragraph{What the critic measures.}
The term ``LLM judge'' conceals substantially different procedures. A judge asked whether a response ``sounds like something this persona would say'' is doing a different task from one asked whether a response resembles the empirical distribution of responses from humans with that persona. Possible targets (persona consistency, behavioral similarity, goal consistency, decision similarity, trajectory similarity, psychological construct validity) are related but non-equivalent. An LLM can produce a response highly consistent with a textual persona while behaving unlike real humans with that persona, so each evaluation must state what its critic is intended to measure.
 
\paragraph{Critic reliability.}
Introducing a critic adds a layer of uncertainty: it may exhibit bias, variance, poor calibration, wording sensitivity, or systematic assumptions about particular demographic or linguistic groups; position, verbosity, and self-preference biases are by now well documented for LLM judges \citep{zheng2023judging,wang2023fair,wataoka2024self,ye2025justice}, and self-preference is causally tied to a judge recognizing its own generations \citep{panickssery2024evaluators}, which matters when the same model family both simulates the user and scores the simulation. Critic reliability should therefore itself be evaluated: if a critic is meant to judge whether two behaviors are similar, some independent reference procedure may be needed to establish that it does so reliably.
 
\section{Sampling, Coverage, and Task-Dependence}
\label{sec:sampling}
 
Because the underlying distributions are not directly observable, empirical evaluation depends on sampling, and a finite human dataset provides only an estimate of the human behavioral distribution. More importantly, the sample may not adequately cover the relevant behavioral space: a simulator can appear faithful on observed examples while behaving very differently in unobserved regions, which is what counterfactual validation against unseen behavior is designed to detect \citep{meshi2026convapparel}. Coverage thus depends not on dataset size alone, particularly when the objective is distribution matching rather than example-level imitation; standardized multi-domain benchmarks are a first step toward making it measurable \citep{hu2026simbench}. Synthetic personas cut the other way, extending coverage into regions no human sample occupies, where fidelity is defined but cannot be estimated, so a judge-only realism score there is a critic judgment, not a measurement.
 
There is likewise no reason to expect one universal fidelity metric to fit every task, because different environments expose different aspects of behavior, a lesson the dialogue community drew a decade ago \citep{pietquin2013survey}. A multiple-choice decision task may permit direct distributional comparison \citep{santurkar2023whose}; negotiation may require trajectory- or strategy-level analysis \citep{zhou2024sotopia}; customer support may emphasize goals and interaction dynamics \citep{yao2024tau,qian2025userbench}; open-ended conversation may require semantic or pragmatic measures. Evaluation should therefore begin from the behavioral construct of interest rather than a preferred metric, specifying what aspect of behavior is measured, under what environment, with what observation procedure, and under what assumptions.
 
\section{Error Decomposition and Reporting Card}
\label{sec:decomposition}
\label{sec:card}
 
We can now collect the pieces. Each stage introduced above is a place the pipeline can fail, and putting them in sequence gives the structure the rest of the paper uses (Figure~\ref{fig:pipeline}):
\begin{equation}
p \;\to\; z \;\to\; P_H(a \mid z) \;\to\; P_L(a \mid z) \;\to\; \text{measurement} \;\to\; \text{empirical estimate}.
\label{eq:pipeline}
\end{equation}
 
\definecolor{llmblue}{HTML}{2F5D9C}
\definecolor{axred}{HTML}{A1352F}
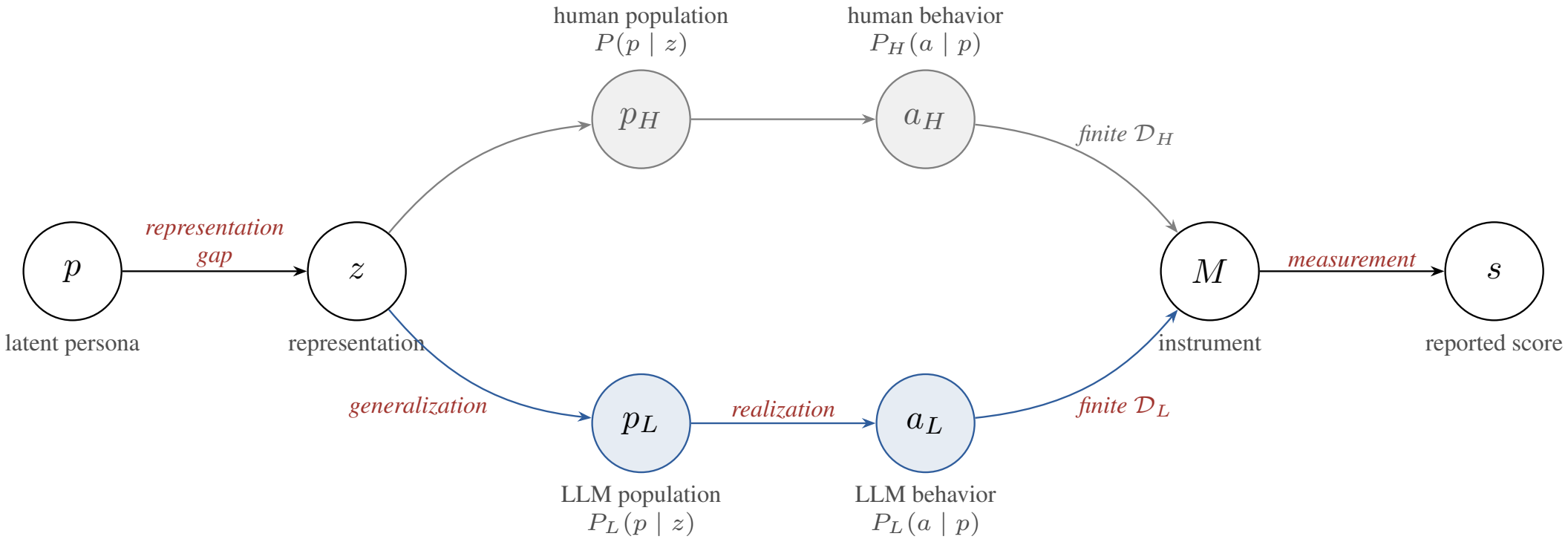
\begin{figure}[t]
\centering
\resizebox{\linewidth}{!}{%
\begin{tikzpicture}[
  x=1cm, y=1cm,
  var/.style={draw, circle, minimum size=1.0cm, inner sep=0pt, line width=0.5pt,
              font=\normalsize, fill=white},
  hum/.style={draw=black!50, fill=black!6, text=black!65},
  llm/.style={draw=llmblue, fill=llmblue!12},
  desc/.style={font=\scriptsize, text=black!70, align=center, inner sep=1.5pt},
  ax/.style={font=\scriptsize\itshape, text=axred, inner sep=1pt},
  edge/.style={-{Stealth[length=4pt,width=3pt]}, line width=0.5pt},
  hedge/.style={edge, draw=black!50},
  ledge/.style={edge, draw=llmblue},
]
\def\dx{2.9}\def\dy{1.55}
\node[var]     (p)  at (0,0)        {$p$};
\node[var]     (z)  at (\dx,0)      {$z$};
\node[var,hum] (pH) at (2*\dx, \dy) {$p_H$};
\node[var,hum] (aH) at (3*\dx, \dy) {$a_H$};
\node[var,llm] (pL) at (2*\dx,-\dy) {$p_L$};
\node[var,llm] (aL) at (3*\dx,-\dy) {$a_L$};
\node[var]     (m)  at (4*\dx,0)    {$M$};
\node[var]     (s)  at (5*\dx,0)    {$s$};
\node[desc, below=2pt of p]  {latent persona};
\node[desc, below=2pt of z]  {representation};
% [CR] P_H(p|z) -> P(p|z) to match Eq. (1) and Sec. 3 (Reviewer 5TtQ)
\node[desc, above=2pt of pH] {human population\\$P(p\mid z)$};
\node[desc, above=2pt of aH] {human behavior\\$P_H(a\mid p)$};
\node[desc, below=2pt of pL] {LLM population\\$P_L(p\mid z)$};
\node[desc, below=2pt of aL] {LLM behavior\\$P_L(a\mid p)$};
\node[desc, below=2pt of m]  {instrument};
\node[desc, below=2pt of s]  {reported score};
\draw[edge]  (p)  -- node[ax, above, align=center]{representation\\gap} (z);
\draw[hedge] (z)  to[bend left=22]  (pH);
\draw[ledge] (z)  to[bend right=22] (pL);
\draw[hedge] (pH) -- (aH);
\draw[ledge] (pL) -- node[ax, above]{realization} (aL);
\draw[hedge] (aH) to[bend left=22]  (m);
\draw[ledge] (aL) to[bend right=22] (m);
\draw[edge]  (m)  -- node[ax, above]{measurement} (s);
\node[ax, anchor=north east] at ($(z)!0.55!(pL)+(-0.22,-0.38)$) {generalization};
\node[ax, anchor=north west] at ($(aL)!0.45!(m)+(0.22,-0.38)$)  {finite $\mathcal{D}_L$};
\node[ax, anchor=south west, text=black!60] at ($(aH)!0.45!(m)+(0.22,0.38)$) {finite $\mathcal{D}_H$};
\end{tikzpicture}}
% [CR] caption: P_H(p|z) -> P(p|z); added sentence explaining what the nodes are (Reviewer 5TtQ)
\caption{The simulation-evaluation pipeline of Section~\ref{sec:decomposition}. A representation $z$ is realized twice along parallel branches, once by humans and once by the LLM, and finite samples of both behaviors feed a measurement procedure $M$ that emits the reported score. Nodes $p_H$ and $p_L$ are personas drawn under $z$ by the human population and by the LLM's prior, and $a_H$, $a_L$ the behaviors they produce; the label beside each node is the conditional it is drawn from (Eqs.~\eqref{eq:human-marginal}--\eqref{eq:llm-marginal}). Neither $p_H$ nor $p_L$ is observed; only $a_H$ and $a_L$ reach $M$. The branches expose the two LLM-side axes separately: generalization is the step from $z$ to the population the model instantiates, $P_L(p \mid z)$ versus the human reference $P(p \mid z)$; realization is the step from that population to behavior, $P_L(a \mid p)$ versus $P_H(a \mid p)$. Each stage localizes one diagnostic axis---representation gap ($p \to z$), generalization and realization (the LLM branch), sampling and coverage (the finite $\mathcal{D}_H, \mathcal{D}_L$), and measurement (the instrument $M$)---but the axes are separated by intervention, not read off the scalar, which is their composition.}
\label{fig:pipeline}
\end{figure}

Each arrow is an axis already developed above: the \emph{representation gap} ($p \to z$, Section~\ref{sec:personas}); \emph{generalization} ($P_L(p \mid z) \neq P(p \mid z)$, Section~\ref{sec:realization}); \emph{realization} ($P_L(a \mid p) \neq P_H(a \mid p)$, Section~\ref{sec:realization}); \emph{measurement} (Sections~\ref{sec:matching}--\ref{sec:critics}); and \emph{sampling and coverage} (Section~\ref{sec:sampling}, splitting into estimation uncertainty and coverage).
 
These are diagnostic axes, not an exact statistical split of an observed fidelity gap. Eq.~\eqref{eq:llm-marginal} shows why: generalization and realization enter $P_L(a \mid z)$ only through an integral, so many different pairs $\bigl(P_L(p \mid z),\, P_L(a \mid p)\bigr)$ produce the same $P_L(a \mid z)$. From the score alone, the two cannot be told apart. The axes need not even add up cleanly: a coarse representation and a critic that shares the simulator's prior can cancel out, leaving a poor simulator looking faithful.
 
What keeps the axes distinct is not arithmetic but intervention. Each one is isolated by a different manipulation---ablating the traits $z$ encodes, probing the population the model assumes, holding the persona fixed, swapping the instrument, resampling the data. Under these interventions the axes separate; under a single passive score they do not. So their non-identifiability from a scalar is not a weakness of the decomposition but a restatement of its point: one number cannot tell you which stage failed, which is exactly what the reporting card below is meant to fix.
 
% [CR] added last two sentences: where controllability sits on the card (Reviewer 5TtQ)
One split deserves emphasis, because a single human-likeness score welds it together. Whether the LLM acts on the persona---whether $P_L(a \mid z)$ reflects what $z$ describes---is a \emph{controllability} question, distinct from whether the persona reflects real people. The two fail independently: a model can be perfectly in-character for ``risk-averse retiree'' while real risk-averse retirees behave in ways the description never anticipated, and pushing harder on the description can lower fidelity \citep{zhu2026realusersim}. Between them sits generalization: even with an adequate $z$, a stereotyped prior lets the model stay on-description while misrepresenting the people behind it---``caricature,'' in the terms of \citet{cheng2023compost}. A high aggregate score can thus mean ``faithful simulator'' or ``model and judge share a stereotype,'' and the merged number cannot tell them apart. This also clarifies the diversity--fidelity--validity framing common in current discussion: those are desiderata, not stages, so naming a pillar localizes a poor score no better than a scalar does. On the card, controllability is therefore a sub-condition of the Realization row rather than a separate axis: it is checked against the description, not against humans, so it is necessary for realization fidelity but never sufficient. Section~\ref{sec:empirical} gives a direct instance, where a profile changes over a third of a model's answers without making them more accurate.
 
\begin{table}[t]
\caption{A per-axis reporting card for simulation-based evaluation. Each row is a term of the decomposition in Section~\ref{sec:decomposition}. The card is non-numeric by design: it records what evidence exists and what it supports, so that an aggregate fidelity score can be read back as the conjunction of its axes rather than a single opaque number.}
\label{tab:card}
\centering
\small
\begin{tabularx}{\textwidth}{@{}lYYY@{}}
\toprule
\textbf{Axis} & \textbf{What to report} & \textbf{Evidence that establishes it} & \textbf{Claim a satisfied row licenses} \\
\midrule
Representation & Which characteristics $z$ encodes, and evidence they are behaviorally sufficient for the target task & Ablation over encoded traits; construct-level checks & That $z$ retains the behaviorally relevant information; not that the model uses it \\
\addlinespace
Generalization & How the model fills traits $z$ leaves unspecified; comparison of $P_L(p \mid z)$ against a target population composition & Population-composition comparison against a chosen reference & That simulated behavior reflects the intended population, not a skewed prior \\
\addlinespace
Realization & Discrepancy $D\bigl(P_H(\cdot \mid z), P_L(\cdot \mid z)\bigr)$ or its proxy at fixed $z$; stability across runs and user models & Distributional and/or critic comparison against human behavior at the same $z$; controllability (on-description behavior) is a precondition, not the evidence & That, at the tested $z$, simulated behavior matches the human distribution (the Generalization row accounts for the prior); sensitivity to model choice. Not licensed by on-description behavior alone \\
\addlinespace
Measurement & Critic identity and target; the aspects it covers; a critic reliability check & Reliability check against an independent reference procedure & That the score measures the intended construct, within stated critic error \\
\addlinespace
Sampling / coverage & Size and construction of $\mathcal{D}_H, \mathcal{D}_L$; estimation uncertainty (finite-$n$) and support coverage of the relevant space, reported separately & Confidence intervals or resampling for uncertainty; coverage analysis over the relevant behavioral space & That the estimate is statistically stable \emph{and} generalizes beyond observed examples \\
\bottomrule
\end{tabularx}
\end{table}

\paragraph{The card.} If fidelity is an aggregate over axes that fail separately, a result should disclose each axis. Table~\ref{tab:card} sketches such a card: one row per term, stating what to report, what evidence establishes it, and what claim it then supports. That last column is the point. When a study has no evidence for an axis, it cannot claim that axis, and so cannot claim overall fidelity---which is exactly the over-claim that \citet{seshadri2026lost} document. The object evaluated shifts accordingly, from the simulator to the pipeline that produced its score. Two studies that report the same axes can then be compared on what their evidence supports, even when the underlying numbers are not directly comparable.
 
We prescribe no metrics per row; the appropriate discrepancy, critic, or coverage measure is task-dependent. One row admits a direct probe: Generalization can be checked by having the model instantiate full personas from $z$, or eliciting the traits it assumes when $z$ is silent, and comparing the marginals with a reference population---estimating $P_L(p \mid z)$ against $P(p \mid z)$ with no behavioral comparison at all. The card is for fidelity, not validity: whether a simulated evaluation predicts real-user outcomes is a further, downstream question \citep{bernard2024towards}, so a study aimed at agent ranking should report that predictive-validity check in addition to the card, not in place of it.

\section{The Decomposition in Practice}
\label{sec:empirical}

% [CR] added sentence on individual-level vs population-level target
The decomposition above is conceptual. To test whether its axes actually separate, we run a preregistered study on Twin-2K-500 \citep{toubia2025twin2k500}, a longitudinal survey panel in which 256 people answered 16 opinion and behavioral items across multiple waves. The same people respond at different times, which lets us ask a concrete question: given what we know about a person, can an LLM predict what they will say next? We test this with Claude Opus~5 and GPT-5.6~Sol as predictors, and Claude Opus~5, GPT-5.6~Sol, and Gemini~3.1~Pro as judges. Because the panel follows the same people, the primary metric is individual-level prediction, a stricter target than the population-level matching of Eq.~\eqref{eq:fidelity}; where the two diverge, we report both.

% [CR] "55.9% stable" now says what it is a share of
A useful feature of this setup is that we hold out the actual answers and can verify every prediction directly---no judge required. This lets us separately ask how well the LLM judges themselves perform, turning the measurement axis from a theoretical concern into a testable one. Human answers are themselves only 55.9\% stable across waves (the share of person--item answers repeated exactly; 76.8\% after coarsening by semantic direction), so these rates set the ceiling before any model is tested.

% [CR] scoped to GPT-5.6 Sol; added the JSD (population-level) result; flagged GPT-4o comparison as post hoc
\paragraph{Representation.} A compact 15-field demographic profile does not help GPT-5.6~Sol predict individual responses. Compared to a baseline where the model sees only the survey question and its response options---no participant information at all---adding the profile changes 35.8\% of the model's answers, but accuracy does not improve ($+1.0 \pm 1.5$). Even a simple majority-vote baseline---predicting each item with its most common answer---outperforms both conditions. The model is responsive to $z$ without being more accurate, a clear case where controllability and fidelity come apart. At the population level the picture differs: the profile lowers the Jensen--Shannon divergence between the model's and humans' answer distributions on 15 of 16 items, so it improves fidelity in the sense of Eq.~\eqref{eq:fidelity} while worsening individual prediction. In a post hoc comparison, swapping the reasoning model (GPT-5.6~Sol) for a standard instruction-following model (GPT-4o) shifts the pattern: GPT-4o makes more helpful individual changes but is less consistent across runs, showing that realization depends on the model even when the representation is identical.

% [CR] retitled and reframed: adding history enriches z; generalization is not isolated here (Reviewer RmaT)
\paragraph{Adding history; realization.} Supplying the person's own prior answers raises accuracy by 20--24 points. But this is entirely because both models (Claude Opus~5 and GPT-5.6~Sol) copy every prior answer verbatim---they reach the human persistence ceiling (55.9\%) without identifying who will change. Adding history enriches $z$ itself, so this arm is a representation intervention; it does not isolate generalization, and the direct probe of $P_L(p \mid z)$ described in Section~\ref{sec:card} is left to future work. Probing realization more carefully with probabilistic predictions reveals a nuance: the models do carry meaningful item-level uncertainty, with their stated entropy correlating with actual human instability ($\rho \approx 0.63$). They know \emph{which questions} are hard, even though they cannot tell \emph{which individuals} will change. Yet what the model \emph{says} (its elicited probability distribution) and what it \emph{does} (its behavior across 100 repeated calls) diverge---the model hedges when asked for probabilities but commits when sampling. And the variation that does appear across repeated calls is 94.3\% driven by the question and only 1.3\% by the persona, confirming that stochasticity is task-structural, not persona-specific.

% [CR] removed "worse than a coin flip" (contradicted BA >= 50%); added self-preference check (Reviewer RmaT)
\paragraph{Measurement.} Since we know the ground truth, we can directly assess whether LLM judges add value. Three judge families are highly repeatable---94.9\% to 100\% test--retest agreement on exact-match decisions---but near-chance at detecting actual matches (balanced accuracy 50--53\% exact, 55.8--61.0\% coarsened). This is not random guessing: the judges almost always predict ``no match,'' achieving high specificity but near-zero sensitivity, so they miss nearly every true match while their balanced accuracy sits at the chance floor. The three judges also disagree with each other on which candidate sources perform best, confirming that the measurement instrument is not neutral. Because the same families act and judge, we also check for self-preference: on coarsened decisions the Claude judge accepts wrong Claude answers about 10 points more often than wrong GPT answers, while the GPT judge shows no such lift for GPT answers and the third-party Gemini judge treats the two alike (Appendix~\ref{app:measurement}).

% [CR] last finding re-described to match the reframing above
Overall, these experiments demonstrate that the decomposition is not merely a conceptual exercise. Each axis we could isolate produces a distinct finding---an uninformative representation, a copying-driven accuracy gain, calibrated item-level uncertainty that diverges from actual sampling behavior, and repeatable but invalid judges---and these findings point in different directions. No single fidelity score could have revealed this structure; it would have merged successes and failures into one opaque number. For full details and additional analyses, see Appendix~\ref{app:longitudinal-study}.

% [CR] new limitations paragraph (Reviewers RmaT and 5TtQ)
\paragraph{Limitations.} The study covers only the discrete regime of Section~\ref{sec:matching}, where direct comparison is possible; whether the axes separate as cleanly for free-text conversation or tool use, where a critic is unavoidable, remains open. It does not isolate the generalization axis, and actors and judges share model families. More broadly, the card asks for human behavior at the same $z$ on the Realization row, which is costly when many representations are compared. Not every row needs it: the Generalization probe needs only population marginals such as census data, and a critic's reliability can be established on a validated subset. Large longitudinal panels such as Twin-2K-500 \citep{toubia2025twin2k500} and interview-based cohorts \citep{park2024thousand} make the realization row affordable for many $z$ at once.

\section{Related Work}
\label{sec:related}
 
Problems studied in isolation become terms of one pipeline; we do not survey these literatures but place each on the map.
 
\paragraph{One study, three effects.}
\citet{seshadri2026lost} evaluate agents on $\tau$-Bench retail tasks against both LLM-simulated and real cross-national users and report three effects the decomposition keeps apart. Agent success shifting by up to nine points with the choice of user LLM is \emph{realization error} as instability. Consistently worse outcomes for African American Vernacular English and Indian English speakers are \emph{generalization error}: the specification $z$ was identical across groups, so the shortfall lies in the prior $P_L(p \mid z)$, and more sampling would not close it. And systematic over- and under-estimation relative to real users is not one of the five terms but their downstream consequence, the loss of predictive validity \citep{bernard2024towards}. A concurrent study with 451 real users finds simulated users too cooperative and uniform, an ``easy mode,'' with lenient LLM evaluators \citep{zhou2026sim2real}: realization and measurement error against a human reference. A human-likeness number would have merged all three.
 
% [CR] added representation-axis sentence (Reviewer 5TtQ)
\paragraph{The literature, by term.}
Each strand of prior work populates one axis. On the \emph{representation} axis, persona variables explain little of the variance in subjective judgments \citep{hu2024persona}, the form of the description changes how well induced behavior matches a reference population \citep{moon2024anthology}, and richer interview-based representations raise individual-level agreement \citep{park2024thousand}; what remains open is behavioral sufficiency for a given task, which the card's first row asks for. Persona consistency, from persona-conditioned dialogue \citep{zhang2018personalizing} to benchmarks such as PersonaGym \citep{samuel2024personagym}, measures \emph{controllability} at fixed $z$ and is silent on the population behind the description. The ``silicon sampling'' critiques \citep{argyle2023out,aher2023using,horton2023homo,park2023generative} are \emph{generalization} findings: models misalign with the opinion distributions they are steered toward \citep{santurkar2023whose}, describe a group's distribution better than they sample it \citep{meister2025benchmarking}, flatten identities \citep{wang2025misportray}, and carry covert dialect prejudice \citep{hofmann2024dialect}. Judge-reliability \citep{zheng2023judging,wang2023fair,wataoka2024self} and measurement-theoretic work \citep{jacobs2021measurement,wallach2025position} supply the \emph{measurement} vocabulary; \citet{barres2025tau2} attack it from the other side, constraining the environment so user actions are pinned down by observable state, shrinking $\mathcal{A}$ toward the comparable regime of Section~\ref{sec:matching}. Closest to per-axis reporting, \citet{meshi2026convapparel} decline to close their ``realism gap'' with one number, keeping statistical alignment, a human-likeness score, and counterfactual \emph{coverage} as separate instruments; test batteries against human data \citep{yoon2024evaluating} and multi-domain benchmarks \citep{hu2026simbench} are companions. As formal antecedents, the dialogue and IR communities long held that no single metric suffices and the choice must follow purpose \citep{schatzmann2006survey,pietquin2013survey,zhang2020evaluating,breuer2024sim4ia}; \citet{balog2024user} cast simulation as an MDP and catalogue validation methods \citep{labhishetty2021tester}---instruments for the measurement slot, not the ways their output fails. \citet{bernard2024towards} separate behavioral similarity (our fidelity target) from predictive validity (what the five terms jointly determine), the gap being why a fidelity card is not a validity certificate---a gap now measured directly, as a realism classifier barely predicts ranking correctness \citep{zerhoudi2026simeval} while simulation-based rankings can beat offline scores \citep{bernard2025limitations}. Persona-based simulation \citep{balog2025user} narrows the representation gap but leaves $P_L(p \mid z)$ untouched, so the skew re-enters as generalization error---one instance of the validity management recent position work urges \citep{anthis2025position}.
 
\section{Conclusion}
\label{sec:conclusion}
 
Human simulation should not be treated as the single problem of making an LLM ``sound human.'' It is a sequence of representation, realization, and measurement problems, and an evaluation should begin not by asking for a universal ``human-likeness benchmark'' but by specifying the target construct and disclosing, row by row, what was measured, with what instrument, on what data, and under what assumptions (Table~\ref{tab:card}). That discipline keeps an independent and often underexamined source of failure---the measurement itself---from being mistaken for a property of the simulator.
 
\bibliographystyle{plainnat}
\bibliography{references}

@article{toubia2025twin2k500,
  author  = {Toubia, Olivier and Gui, George Z. and Peng, Tianyi and Merlau, Daniel J. and Li, Ang and Chen, Haozhe},
  title   = {Database Report: {Twin-2K-500}: A Data Set for Building Digital Twins of over 2,000 People Based on Their Answers to over 500 Questions},
  journal = {Marketing Science},
  year    = {2025},
  volume  = {44},
  number  = {6},
  pages   = {1446--1455},
  doi     = {10.1287/mksc.2025.0262},
  url     = {https://doi.org/10.1287/mksc.2025.0262}
}

@article{balog2024user,
  author  = {Krisztian Balog and ChengXiang Zhai},
  title   = {User Simulation for Evaluating Information Access Systems},
  journal = {Foundations and Trends in Information Retrieval},
  volume  = {18},
  number  = {1--2},
  pages   = {1--261},
  year    = {2024}
}

@article{barres2025tau2,
  author  = {Victor Barres and Honghua Dong and Soham Ray and Xujie Si and Karthik Narasimhan},
  title   = {$\tau^2$-bench: Evaluating Conversational Agents in a Dual-Control Environment},
  journal = {arXiv preprint arXiv:2506.07982},
  year    = {2025}
}

@inproceedings{bernard2024towards,
  author    = {Nolwenn Bernard and Krisztian Balog},
  title     = {Towards a Formal Characterization of User Simulation Objectives in Conversational Information Access},
  booktitle = {Proceedings of the 2024 ACM SIGIR International Conference on the Theory of Information Retrieval (ICTIR)},
  year      = {2024}
}

@article{meshi2026convapparel,
  author  = {Ofer Meshi and Krisztian Balog and Sally Goldman and Avi Caciularu and Guy Tennenholtz and Jihwan Jeong and Amir Globerson and Craig Boutilier},
  title   = {{ConvApparel}: A Benchmark Dataset and Validation Framework for User Simulators in Conversational Recommenders},
  journal = {arXiv preprint arXiv:2602.16938},
  year    = {2026}
}

@article{seshadri2026lost,
  author  = {Preethi Seshadri and Samuel Cahyawijaya and Ayomide Odumakinde and Sameer Singh and Seraphina Goldfarb-Tarrant},
  title   = {Lost in Simulation: {LLM}-Simulated Users are Unreliable Proxies for Human Users in Agentic Evaluations},
  journal = {arXiv preprint arXiv:2601.17087},
  year    = {2026}
}

@article{schatzmann2006survey,
  author  = {Jost Schatzmann and Karl Weilhammer and Matt Stuttle and Steve Young},
  title   = {A Survey of Statistical User Simulation Techniques for Reinforcement-Learning of Dialogue Management Strategies},
  journal = {The Knowledge Engineering Review},
  volume  = {21},
  number  = {2},
  pages   = {97--126},
  year    = {2006}
}

@article{pietquin2013survey,
  author  = {Olivier Pietquin and Helen Hastie},
  title   = {A Survey on Metrics for the Evaluation of User Simulations},
  journal = {The Knowledge Engineering Review},
  volume  = {28},
  number  = {1},
  pages   = {59--73},
  year    = {2013}
}

@article{balog2025user,
  author  = {Krisztian Balog and ChengXiang Zhai},
  title   = {User Simulation in the Era of Generative {AI}: User Modeling, Synthetic Data Generation, and System Evaluation},
  journal = {arXiv preprint arXiv:2501.04410},
  year    = {2025}
}

@article{qian2025userbench,
  author  = {Cheng Qian and Zuxin Liu and Akshara Prabhakar and Zhiwei Liu and Jianguo Zhang and Haolin Chen and Heng Ji and Weiran Yao and Shelby Heinecke and Silvio Savarese and Caiming Xiong and Huan Wang},
  title   = {{UserBench}: An Interactive Gym Environment for User-Centric Agents},
  journal = {arXiv preprint arXiv:2507.22034},
  year    = {2025}
}

@article{yao2024tau,
  author  = {Shunyu Yao and Noah Shinn and Pedram Razavi and Karthik Narasimhan},
  title   = {$\tau$-bench: A Benchmark for Tool-Agent-User Interaction in Real-World Domains},
  journal = {arXiv preprint arXiv:2406.12045},
  year    = {2024}
}

@inproceedings{zhou2024sotopia,
  author    = {Xuhui Zhou and Hao Zhu and Leena Mathur and Ruohong Zhang and Haofei Yu and Zhengyang Qi and Louis-Philippe Morency and Yonatan Bisk and Daniel Fried and Graham Neubig and Maarten Sap},
  title     = {{SOTOPIA}: Interactive Evaluation for Social Intelligence in Language Agents},
  booktitle = {International Conference on Learning Representations (ICLR)},
  year      = {2024}
}

@inproceedings{park2023generative,
  author    = {Joon Sung Park and Joseph C. O'Brien and Carrie Jun Cai and Meredith Ringel Morris and Percy Liang and Michael S. Bernstein},
  title     = {Generative Agents: Interactive Simulacra of Human Behavior},
  booktitle = {Proceedings of the 36th Annual ACM Symposium on User Interface Software and Technology (UIST)},
  year      = {2023}
}

@inproceedings{zhang2018personalizing,
  author    = {Saizheng Zhang and Emily Dinan and Jack Urbanek and Arthur Szlam and Douwe Kiela and Jason Weston},
  title     = {Personalizing Dialogue Agents: {I} Have a Dog, Do You Have Pets Too?},
  booktitle = {Proceedings of the 56th Annual Meeting of the Association for Computational Linguistics (ACL)},
  pages     = {2204--2213},
  year      = {2018}
}

@inproceedings{samuel2024personagym,
  author    = {Vinay Samuel and Henry Peng Zou and Yue Zhou and Shreyas Chaudhari and Ashwin Kalyan and Tanmay Rajpurohit and Ameet Deshpande and Karthik Narasimhan and Vishvak Murahari},
  title     = {{PersonaGym}: Evaluating Persona Agents and {LLMs}},
  booktitle = {Findings of the Association for Computational Linguistics: EMNLP 2025},
  pages     = {6999--7022},
  year      = {2025}
}

@article{argyle2023out,
  author  = {Lisa P. Argyle and Ethan C. Busby and Nancy Fulda and Joshua R. Gubler and Christopher Rytting and David Wingate},
  title   = {Out of One, Many: Using Language Models to Simulate Human Samples},
  journal = {Political Analysis},
  volume  = {31},
  number  = {3},
  pages   = {337--351},
  year    = {2023}
}

@inproceedings{aher2023using,
  author    = {Gati V. Aher and Rosa I. Arriaga and Adam Tauman Kalai},
  title     = {Using Large Language Models to Simulate Multiple Humans and Replicate Human Subject Studies},
  booktitle = {Proceedings of the 40th International Conference on Machine Learning (ICML)},
  year      = {2023}
}

@inproceedings{santurkar2023whose,
  author    = {Shibani Santurkar and Esin Durmus and Faisal Ladhak and Cinoo Lee and Percy Liang and Tatsunori Hashimoto},
  title     = {Whose Opinions Do Language Models Reflect?},
  booktitle = {Proceedings of the 40th International Conference on Machine Learning (ICML)},
  pages     = {29971--30004},
  year      = {2023}
}

@article{wang2025misportray,
  author  = {Angelina Wang and Jamie Morgenstern and John P. Dickerson},
  title   = {Large Language Models That Replace Human Participants Can Harmfully Misportray and Flatten Identity Groups},
  journal = {Nature Machine Intelligence},
  volume  = {7},
  pages   = {400--411},
  year    = {2025}
}

@inproceedings{meister2025benchmarking,
  author    = {Nicole Meister and Carlos Guestrin and Tatsunori Hashimoto},
  title     = {Benchmarking Distributional Alignment of Large Language Models},
  booktitle = {Proceedings of the 2025 Conference of the Nations of the Americas Chapter of the Association for Computational Linguistics (NAACL)},
  pages     = {24--49},
  year      = {2025}
}

@article{hofmann2024dialect,
  author  = {Valentin Hofmann and Pratyusha Ria Kalluri and Dan Jurafsky and Sharese King},
  title   = {{AI} Generates Covertly Racist Decisions About People Based on Their Dialect},
  journal = {Nature},
  volume  = {633},
  pages   = {147--154},
  year    = {2024}
}

@inproceedings{zheng2023judging,
  author    = {Lianmin Zheng and Wei-Lin Chiang and Ying Sheng and Siyuan Zhuang and Zhanghao Wu and Yonghao Zhuang and Zi Lin and Zhuohan Li and Dacheng Li and Eric P. Xing and Hao Zhang and Joseph E. Gonzalez and Ion Stoica},
  title     = {Judging {LLM}-as-a-Judge with {MT-Bench} and {Chatbot Arena}},
  booktitle = {Advances in Neural Information Processing Systems (NeurIPS), Datasets and Benchmarks Track},
  year      = {2023}
}

@inproceedings{wang2023fair,
  author    = {Peiyi Wang and Lei Li and Liang Chen and Zefan Cai and Dawei Zhu and Binghuai Lin and Yunbo Cao and Lingpeng Kong and Qi Liu and Tianyu Liu and Zhifang Sui},
  title     = {Large Language Models Are Not Fair Evaluators},
  booktitle = {Proceedings of the 62nd Annual Meeting of the Association for Computational Linguistics (ACL)},
  pages     = {9440--9450},
  year      = {2024}
}

@article{wataoka2024self,
  author  = {Koki Wataoka and Tsubasa Takahashi and Ryokan Ri},
  title   = {Self-Preference Bias in {LLM}-as-a-Judge},
  journal = {arXiv preprint arXiv:2410.21819},
  year    = {2024}
}

@inproceedings{jacobs2021measurement,
  author    = {Abigail Z. Jacobs and Hanna Wallach},
  title     = {Measurement and Fairness},
  booktitle = {Proceedings of the ACM Conference on Fairness, Accountability, and Transparency (FAccT)},
  pages     = {375--385},
  year      = {2021}
}

@inproceedings{wallach2025position,
  author    = {Hanna Wallach and Meera Desai and A. Feder Cooper and Angelina Wang and Chad Atalla and Solon Barocas and Su Lin Blodgett and Alexandra Chouldechova and Emily Corvi and P. Alex Dow and Jean Garcia-Gathright and Alexandra Olteanu and Nicholas Pangakis and Stefanie Reed and Emily Sheng and Dan Vann and Jennifer Wortman Vaughan and Matthew Vogel and Hannah Washington and Abigail Z. Jacobs},
  title     = {Position: Evaluating Generative {AI} Systems Is a Social Science Measurement Challenge},
  booktitle = {Proceedings of the 42nd International Conference on Machine Learning (ICML)},
  year      = {2025}
}

@inproceedings{pillutla2021mauve,
  author    = {Krishna Pillutla and Swabha Swayamdipta and Rowan Zellers and John Thickstun and Sean Welleck and Yejin Choi and Zaid Harchaoui},
  title     = {{MAUVE}: Measuring the Gap Between Neural Text and Human Text Using Divergence Frontiers},
  booktitle = {Advances in Neural Information Processing Systems (NeurIPS)},
  year      = {2021}
}

@inproceedings{hu2026simbench,
  author    = {Tiancheng Hu and Joachim Baumann and Lorenzo Lupo and Nigel Collier and Dirk Hovy and Paul R{\"o}ttger},
  title     = {{SimBench}: Benchmarking the Ability of Large Language Models to Simulate Human Behaviors},
  booktitle = {International Conference on Learning Representations (ICLR)},
  year      = {2026}
}

@inproceedings{yoon2024evaluating,
  author    = {{Se-eun} Yoon and Zhankui He and Jessica Maria Echterhoff and Julian McAuley},
  title     = {Evaluating Large Language Models as Generative User Simulators for Conversational Recommendation},
  booktitle = {Proceedings of the 2024 Conference of the North American Chapter of the Association for Computational Linguistics (NAACL)},
  pages     = {1490--1504},
  year      = {2024}
}

@inproceedings{cheng2023compost,
  author    = {Myra Cheng and Tiziano Piccardi and Diyi Yang},
  title     = {{CoMPosT}: Characterizing and Evaluating Caricature in {LLM} Simulations},
  booktitle = {Proceedings of the 2023 Conference on Empirical Methods in Natural Language Processing (EMNLP)},
  pages     = {10853--10875},
  year      = {2023}
}

@inproceedings{dominguez2024questioning,
  author    = {Ricardo Dominguez-Olmedo and Moritz Hardt and Celestine Mendler-D{\"u}nner},
  title     = {Questioning the Survey Responses of Large Language Models},
  booktitle = {Advances in Neural Information Processing Systems (NeurIPS)},
  volume    = {37},
  pages     = {45850--45878},
  year      = {2024}
}

@techreport{horton2023homo,
  author      = {John J. Horton},
  title       = {Large Language Models as Simulated Economic Agents: What Can We Learn from Homo Silicus?},
  institution = {National Bureau of Economic Research},
  year        = {2023}
}

@article{park2024thousand,
  author  = {Joon Sung Park and Carolyn Q. Zou and Aaron Shaw and Benjamin Mako Hill and Carrie Cai and Meredith Ringel Morris and Robb Willer and Percy Liang and Michael S. Bernstein},
  title   = {Generative Agent Simulations of 1,000 People},
  journal = {arXiv preprint arXiv:2411.10109},
  year    = {2024}
}

@inproceedings{anthis2025position,
  author    = {Jacy Reese Anthis and Ryan Liu and Sean M. Richardson and Austin C. Kozlowski and Bernard Koch and Erik Brynjolfsson and James Evans and Michael S. Bernstein},
  title     = {Position: {LLM} Social Simulations Are a Promising Research Method},
  booktitle = {Proceedings of the 42nd International Conference on Machine Learning (ICML), Position Paper Track},
  year      = {2025}
}

@article{breuer2024sim4ia,
  author  = {Timo Breuer and Christin Katharina Kreutz and Norbert Fuhr and Krisztian Balog and Philipp Schaer and Nolwenn Bernard and Ingo Frommholz and Marcel Gohsen and Kaixin Ji and Gareth J. F. Jones and others},
  title   = {Report on the Workshop on Simulations for Information Access ({Sim4IA} 2024) at {SIGIR} 2024},
  journal = {arXiv preprint arXiv:2409.18024},
  year    = {2024}
}

@inproceedings{zhang2020evaluating,
  author    = {Shuo Zhang and Krisztian Balog},
  title     = {Evaluating Conversational Recommender Systems via User Simulation},
  booktitle = {Proceedings of the 26th ACM SIGKDD International Conference on Knowledge Discovery \& Data Mining (KDD)},
  pages     = {1512--1520},
  year      = {2020}
}

@inproceedings{sun2021simulating,
  author    = {Weiwei Sun and Shuo Zhang and Krisztian Balog and Zhaochun Ren and Pengjie Ren and Zhumin Chen and Maarten de Rijke},
  title     = {Simulating User Satisfaction for the Evaluation of Task-Oriented Dialogue Systems},
  booktitle = {Proceedings of the 44th International ACM SIGIR Conference on Research and Development in Information Retrieval},
  year      = {2021}
}

@inproceedings{sekulic2022evaluating,
  author    = {Ivan Sekuli{\'c} and Mohammad Aliannejadi and Fabio Crestani},
  title     = {Evaluating Mixed-Initiative Conversational Search Systems via User Simulation},
  booktitle = {Proceedings of the 15th ACM International Conference on Web Search and Data Mining (WSDM)},
  pages     = {888--896},
  year      = {2022}
}

@inproceedings{zhang2024usimagent,
  author    = {Erhan Zhang and Xingzhu Wang and Peiyuan Gong and Yankai Lin and Jiaxin Mao},
  title     = {{USimAgent}: Large Language Models for Simulating Search Users},
  booktitle = {Proceedings of the 47th International ACM SIGIR Conference on Research and Development in Information Retrieval},
  pages     = {2687--2692},
  year      = {2024}
}

@article{zhou2026sim2real,
  author  = {Xuhui Zhou and Weiwei Sun and Qianou Ma and Yiqing Xie and Jiarui Liu and Weihua Du and Sean Welleck and Yiming Yang and Graham Neubig and Tongshuang Wu and Maarten Sap},
  title   = {Mind the {Sim2Real} Gap in User Simulation for Agentic Tasks},
  journal = {arXiv preprint arXiv:2603.11245},
  year    = {2026}
}

@inproceedings{moon2024anthology,
  title     = {Virtual Personas for Language Models via an Anthology of Backstories},
  author    = {Moon, Suhong and Abdulhai, Marwa and Kang, Minwoo and Suh, Joseph and Soedarmadji, Widyadewi and Behar, Eran Kohen and Chan, David M.},
  booktitle = {Proceedings of the 2024 Conference on Empirical Methods in Natural Language Processing (EMNLP)},
  pages     = {19864--19897},
  year      = {2024}
}

@inproceedings{hu2024persona,
  title     = {Quantifying the Persona Effect in {LLM} Simulations},
  author    = {Hu, Tiancheng and Collier, Nigel},
  booktitle = {Proceedings of the 62nd Annual Meeting of the Association for Computational Linguistics (ACL)},
  pages     = {10289--10307},
  year      = {2024}
}

@article{bisbee2024synthetic,
  title     = {Synthetic Replacements for Human Survey Data? The Perils of Large Language Models},
  author    = {Bisbee, James and Clinton, Joshua D. and Dorff, Cassy and Kenkel, Brenton and Larson, Jennifer M.},
  journal   = {Political Analysis},
  volume    = {32},
  number    = {4},
  pages     = {401--416},
  year      = {2024}
}

@inproceedings{gupta2024bias,
  title     = {Bias Runs Deep: Implicit Reasoning Biases in Persona-Assigned {LLMs}},
  author    = {Gupta, Shashank and Shrivastava, Vaishnavi and Deshpande, Ameet and Kalyan, Ashwin and Clark, Peter and Sabharwal, Ashish and Khot, Tushar},
  booktitle = {International Conference on Learning Representations (ICLR)},
  year      = {2024}
}

@inproceedings{sorensen2024pluralistic,
  title     = {Position: A Roadmap to Pluralistic Alignment},
  author    = {Sorensen, Taylor and Moore, Jared and Fisher, Jillian and Gordon, Mitchell L. and Mireshghallah, Niloofar and Rytting, Christopher Michael and Ye, Andre and Jiang, Liwei and Lu, Ximing and Dziri, Nouha and Althoff, Tim and Choi, Yejin},
  booktitle = {Proceedings of the 41st International Conference on Machine Learning (ICML)},
  pages     = {46280--46302},
  year      = {2024}
}

@inproceedings{ye2025justice,
  title     = {Justice or Prejudice? Quantifying Biases in {LLM}-as-a-Judge},
  author    = {Ye, Jiayi and Wang, Yanbo and Huang, Yue and Chen, Dongping and Zhang, Qihui and Moniz, Nuno and Gao, Tian and Geyer, Werner and Huang, Chao and Chen, Pin-Yu and Chawla, Nitesh V. and Zhang, Xiangliang},
  booktitle = {International Conference on Learning Representations (ICLR)},
  year      = {2025}
}

@inproceedings{panickssery2024evaluators,
  title     = {{LLM} Evaluators Recognize and Favor Their Own Generations},
  author    = {Panickssery, Arjun and Bowman, Samuel R. and Feng, Shi},
  booktitle = {Advances in Neural Information Processing Systems (NeurIPS)},
  volume    = {37},
  year      = {2024}
}

@inproceedings{rottger2024compass,
  title     = {Political Compass or Spinning Arrow? Towards More Meaningful Evaluations for Values and Opinions in Large Language Models},
  author    = {R{\"o}ttger, Paul and Hofmann, Valentin and Pyatkin, Valentina and Hinck, Musashi and Kirk, Hannah Rose and Sch{\"u}tze, Hinrich and Hovy, Dirk},
  booktitle = {Proceedings of the 62nd Annual Meeting of the Association for Computational Linguistics (ACL)},
  pages     = {15295--15311},
  year      = {2024}
}

@inproceedings{zerhoudi2026simeval,
  title     = {{SimEval-IR}: A Unified Toolkit and Benchmark Suite for Evaluating User Simulators and Search Sessions},
  author    = {Zerhoudi, Saber},
  booktitle = {Proceedings of the 49th International ACM SIGIR Conference on Research and Development in Information Retrieval (SIGIR)},
  year      = {2026}
}

@inproceedings{labhishetty2021tester,
  title     = {An Exploration of Tester-based Evaluation of User Simulators for Comparing Interactive Retrieval Systems},
  author    = {Labhishetty, Sahiti and Zhai, ChengXiang},
  booktitle = {Proceedings of the 44th International ACM SIGIR Conference on Research and Development in Information Retrieval (SIGIR)},
  pages     = {1598--1602},
  year      = {2021}
}

@inproceedings{bernard2025limitations,
  title     = {Limitations of Current Evaluation Practices for Conversational Recommender Systems and the Potential of User Simulation},
  author    = {Bernard, Nolwenn and Balog, Krisztian},
  booktitle = {Proceedings of the 2025 Annual International ACM SIGIR Conference on Research and Development in Information Retrieval in the Asia Pacific Region (SIGIR-AP)},
  pages     = {261--271},
  year      = {2025}
}

@article{zhu2026realusersim,
  title     = {{RealUserSim}: Bridging the Reality Gap in Agent Benchmarking via Grounded User Simulation},
  author    = {Zhu, Ming and Tan, Juntao and Murthy, Rithesh and Qiu, Jielin and Yang, Liangwei and Zhao, Wenting and Savarese, Silvio and Heinecke, Shelby and Wang, Huan},
  journal   = {arXiv preprint arXiv:2605.20204},
  year      = {2026}
}

\appendix

\clearpage
\section{Empirical Companion: Behavioral Prediction Across Survey Waves}
\label{app:longitudinal-study}

% [CR] "tests that claim" -> "probes"; notes which axes are isolated
The decomposition in Sections~\ref{sec:personas}--\ref{sec:card} claims that a single
fidelity score aggregates five separable axes---representation, generalization,
realization, measurement, and sampling/coverage---and that the axes are distinguished by
intervention, not from a scalar. This appendix probes that claim with a preregistered
survey-wave study. Each experimental arm targets one or two axes while holding the
others fixed, so the results can be read back through the reporting card
(Table~\ref{tab:card}): findings that move independently under different interventions,
and that a single aggregate score would merge. The study isolates the representation,
realization, and measurement axes; it does not isolate generalization (see
Section~\ref{app:history}).

% [CR] Generalization row relabelled: adding history enriches z (Reviewer RmaT)
\begin{table}[H]
\centering
\caption{How the survey-wave study relates to the five-axis decomposition. Each row
identifies its intervention and licensed claim; no cross-axis average is formed.}
\label{tab:longitudinal-axis-map}
\small
\setlength{\tabcolsep}{5pt}
\begin{tabular}{p{0.18\linewidth}p{0.34\linewidth}p{0.38\linewidth}}
\toprule
Axis & Intervention or control & Licensed interpretation \\
\midrule
Representation & Frozen 15-field compact profile versus a question-only control for
the same withheld Wave 1--3 targets & Tests whether $z$ adds participant-specific
predictive information beyond the question and response options; it does not establish
general behavioral sufficiency. \\
Representation (enriched $z$) & Add the person's Wave 1--3 answers to the same 16 target
items & Measures the incremental predictive value of observed target history for
held-out Wave 4. Enriches $z$; does not isolate generalization, since $P_L(p \mid z)$ is
not probed. \\
Realization & Point predictions, full categorical distributions, entropy, calibration,
and marginal distribution comparison & Separates point accuracy from uncertainty and
population-distribution behavior. \\
Measurement & Human, GPT, and Claude candidate bundles judged source-blind by three
judge families in two repeats & Separates critic validity from critic test--retest
reliability and exposes source-specific behavior, including self-preference. \\
Sampling / coverage & Same 256 people, 32 balanced strata, 16 items, and participant-
clustered inference & Establishes coverage of the registered cohort, not population
representativeness. \\
\bottomrule
\end{tabular}
\end{table}

\subsection{Data: a longitudinal survey panel}

The underlying data come from Twin-2K-500 \citep{toubia2025twin2k500}, a longitudinal
survey panel in which 2,058 US residents answered the same questions across four
collection periods, called \emph{waves}. Because the same people respond at different
times, the panel lets us ask a concrete prediction question: given what a person said
earlier, can a model predict what they will say later?

\paragraph{The cohort.}
From the full panel we select a balanced cohort of 256 participants: eight from each of
32 demographic cells formed by sex at birth (2 groups), age band (4), and US region (4).
Selection follows a deterministic ordering fixed before any model call, using no Wave~4
answers, model outputs, or judge scores. The cohort is balanced for coverage analysis;
it is not weighted to represent the US population. A 32-person subset was set aside as a
pilot for the categorical-repeat extension; the remaining 224 form the primary cohort
for that extension. All other analyses use the full 256 participants.

\paragraph{The persona representation.}
Each participant is described by a compact 15-field profile---demographics (age, sex,
region, education, relationship status) and behavioral self-reports (spending habits,
shopping style). This profile is the representation $z$ from Section~\ref{sec:personas}:
the information the model receives about who it is supposed to be. It deliberately omits
the participant's answers to the 16 target questions, so those answers can serve as
held-out ground truth.

\paragraph{The target items.}
The 16 targets are fixed-choice opinion and behavioral items---questions about policy
preferences, risk judgments, and consumer choices---each with a categorical response
scale. Although the panel spans three earlier waves, each target item was asked in only
one of them, so every participant has exactly one source-period answer per item, not
three. Wave~4 asked all 16 items again; that Wave~4 answer is the prediction target
throughout. It is held out from every model and judge request, and our pipeline rejects
any prompt containing a Wave~4 marker.

% [CR] added sentence: individual-level metric vs population-level fidelity
\paragraph{Metrics.}
The primary metric is exact categorical match between the predicted and actual Wave~4
answer. As we show below (Section~\ref{app:coverage}), humans themselves agree with
their own earlier answer only 55.9\% of the time at this granularity. We therefore also
report a coarsened metric that groups responses by semantic direction (negative,
midpoint, or positive), where the human baseline rises to 76.8\%. Binary items are
unchanged under coarsening. These are individual-level metrics, stricter than the
population-level fidelity of Eq.~\eqref{eq:fidelity}; where we also compare answer
distributions, we say so.

\subsection{Experimental setup}

We prompt LLMs to play two roles. An \emph{actor} receives a participant's profile (and
optionally their earlier answers) and predicts what they will say in Wave~4. A
\emph{judge} receives a candidate answer and assesses whether it matches the person. The
actors are Claude Opus~5 and GPT-5.6~Sol; the judges add Gemini~3.1~Pro.

% [CR] "one per axis" removed; the history arm is no longer labelled generalization
The experiment has four arms.

\paragraph{Representation axis.}
\emph{Question: does the profile carry participant-specific information?}
The actor sees only the 15-field profile and a survey question. A matched control
removes the profile, keeping only the question and its response options. If the profile
is informative, the profile condition should outperform the question-only condition.

\paragraph{History arm (enriched representation).}
\emph{Question: does the person's own history help?}
The actor now sees the profile \emph{plus} the participant's earlier answer to each of
the 16 target items, and predicts Wave~4. The comparison is against a matched prediction
made without that history.

\paragraph{Realization axis.}
\emph{Question: can the model express calibrated uncertainty?}
Instead of picking one answer, the actor assigns a probability to every response option.
Brier score and log loss measure how well those probabilities match the outcome; entropy
measures the model's stated uncertainty. We also ask whether higher entropy tracks
higher actual human change rates across 78 item-by-prior-answer groups.

\paragraph{Measurement axis.}
\emph{Question: can LLM judges tell whether a prediction is correct?}
Each judge evaluates candidate bundles without knowing which model produced them or what
the person actually said in Wave~4. The candidates include the person's own earlier
answers alongside model predictions, so human and model answers are judged under the
same conditions. Each judge scores every bundle twice to assess test--retest reliability.
% [CR] VERIFY, then uncomment: the 41.2% match rate in A.7 equals the mean of
% 55.9 / 35.3 / 32.4, which implies the model candidates are the no-history predictions.
% The model candidates are the no-history point predictions of Table~\ref{tab:longitudinal-history}
% (``No history~1''), so judges see three sources with different underlying match rates.

\subsection{Human baseline: how stable are the answers?}
\label{app:coverage}

% [CR] removed "barely above a coin flip"; 55.9% is a share of person-item answers
Before testing any model, it helps to know how much the human answers themselves change
across waves---since this sets the ceiling for any predictor. Human answers are not
fixed: in only 55.9\% of person--item cells do participants give exactly the same answer
in Wave~4 as in Wave~1--3. This is why coarsening matters: grouping by direction raises
human self-agreement to 76.8\%, giving a more informative baseline to compare against.
The remaining 23.2\% are genuine direction changes. All model results below should be
read against these two ceilings.

\subsection{Representation axis: does $z$ carry participant-specific signal?}
\label{app:representation}

With the human baseline at 55.9\% exact (76.8\% coarsened), the question is whether
the 15-field persona profile helps the model get closer to that ceiling. We compare the
profile against a question-only control that removes all participant-specific
information. Table~\ref{tab:source-period-persona-value} reports the results: adding the
profile does not improve prediction. Exact accuracy is 32.7\% with the profile versus
31.7\% with the question alone, a difference of $+1.0 \pm 1.5$ that does not exclude
zero. The coarsened difference is $-1.4 \pm 1.3$, opposite to the registered direction.
We report run-to-run consistency in the table, though with only two runs per condition
these numbers should be taken with a grain of salt. A simple majority-vote
baseline---predicting each item with its most common answer in the rest of the
cohort---reaches 39.7\% exact and 67.7\% coarsened accuracy, above both GPT inputs. The
compact profile does not outperform majority vote.

\begin{table}[H]
\centering
\caption{Prediction of withheld Wave 1--3 source-period answers. Run-to-run
consistency is based on only two runs and should be interpreted cautiously.}
\label{tab:source-period-persona-value}
\small
\setlength{\tabcolsep}{5pt}
\begin{tabular}{lrrrc}
\toprule
Input & Run & Exact (\%) & Coarsened (\%) & Run-to-run consistency (\%) \\
\midrule
Compact persona & 1 & 32.9 & 63.7 & \\
Compact persona & 2 & 32.5 & 63.3 & 80.6 \\
\addlinespace
Question only & 1 & 31.8 & 64.9 & \\
Question only & 2 & 31.6 & 65.0 & 87.7 \\
\bottomrule
\end{tabular}
\end{table}

\begin{figure}[t]
\centering
\includegraphics[width=\linewidth]{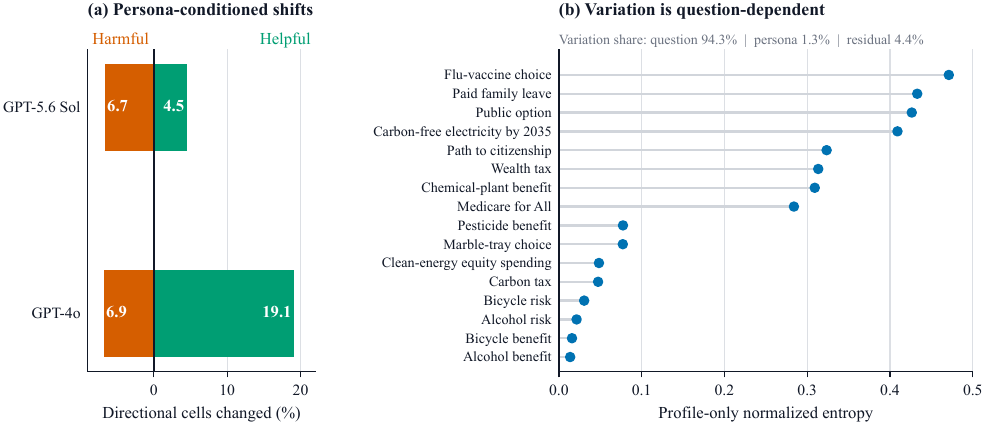}
\caption{Two post hoc diagnostics of persona-conditioned realization. (a) Persona
conditioning changes directional predictions helpfully or harmfully at actor-specific
rates; values are percentages of 7,226 eligible cells. (b) Across 100 independent
GPT-5.6 profile-only calls per participant, consistency varies primarily by question.
The residual combines persona--question interaction with finite-repeat estimation
noise.}
\label{fig:persona-diagnostics}
\end{figure}

% [CR] last sentence ties the JSD result to the population-level definition
\paragraph{The profile changes answers but does not improve them.}
Adding the profile causes GPT-5.6 to change 35.8\% of its answers, so the model is
clearly responsive to the persona information. But these changes do not translate into
accuracy gains: exact accuracy rises by only $1.0$ point, while directional accuracy
(whether the model gets the right side of the scale) actually falls by $2.2 \pm 1.4$
points (Table~\ref{tab:actor-sensitivity},
Figure~\ref{fig:persona-diagnostics}a). An interesting tension emerges: persona
conditioning improves the model's \emph{aggregate} distributional alignment with the
human population (lower Jensen--Shannon divergence for 15 of 16 items) while making its
\emph{individual-level} predictions worse. Matching the population distribution and
predicting the right person are not the same thing; under the population-level
definition of Eq.~\eqref{eq:fidelity}, the profile is a modest fidelity gain.

% [CR] Naive Bayes vs LLM noted; GPT-4o flagged as post hoc
\paragraph{More baselines.}
To test whether the profile contains recoverable individual-level signal at all, we
train a simple Naive Bayes classifier on the 15 fields. It reaches 34.7\% exact and
62.0\% coarsened accuracy---below the majority-vote baseline---finding no readily
extractable signal, though its exact accuracy is slightly above the LLM given the same
profile (32.7\%). In a post hoc comparison, we also contrast a reasoning model
(GPT-5.6~Sol) with a standard instruction-following model (GPT-4o) on the same inputs.
GPT-4o shows a larger positive directional effect but is substantially less consistent
across runs (Table~\ref{tab:actor-sensitivity}, Figure~\ref{fig:persona-diagnostics}a).
Because model family and inference mode change together, this comparison does not
isolate reasoning as the sole cause, but it illustrates that the realization axis is
model-dependent.

\begin{table}[t]
\centering
\caption{Post hoc actor comparison for source-period prediction. Helpful shifts are
profile-induced answer changes that move toward the human truth; harmful shifts move
away. For GPT-5.6, 316 of the 485 harmful shifts land on the midpoint rather than
reversing direction.}
\label{tab:actor-sensitivity}
\small
\setlength{\tabcolsep}{5pt}
\begin{tabular}{lrrrr}
\toprule
Actor & Exact diff. & Directional diff. & Helpful / harmful & Run-to-run consistency \\
\midrule
GPT-5.6 Sol & $+1.0$ & $-2.2$ & 324 / 485 & 80.6 \\
GPT-4o & $+2.6$ & $+12.3$ & 1,382 / 496 & 60.9 \\
\bottomrule
\end{tabular}
\end{table}

% [CR] "first-stage failure" now scoped to individual-level prediction
\paragraph{Axis-level interpretation.}
The profile does not beat a question-only control. A simple classifier cannot extract
individual-level signal from the 15 fields either. And while the model does change its
answers when given the profile, it does not get more of them right.

Together, these point to a first-stage failure for individual-level prediction: the
representation $z$ is too coarse for this task. Better realization or better
measurement downstream cannot recover information that $z$ never contained.

\FloatBarrier

% [CR] retitled and reframed: history enriches z; generalization not isolated (Reviewer RmaT)
\subsection{Adding history: history-aware prediction of Wave 4}
\label{app:history}

The previous section showed that the profile alone does not help. What if the model
also sees the person's own earlier answers? Adding them gives the model
participant-specific behavioral evidence, not just demographics, so it enriches the
representation $z$ itself and narrows the representation gap. Any accuracy gain then
reflects how the model \emph{uses} that evidence. Because the intervention changes $z$
rather than probing the population the model assumes for a fixed $z$, it does not
isolate the generalization axis; the direct probe of $P_L(p \mid z)$ described in
Section~\ref{sec:card} is left to future work.

When given the person's earlier answers, both Claude Opus~5 and GPT-5.6~Sol reproduce
them verbatim---every single one. Their history-aware accuracy therefore hits the human
baseline exactly: 55.9\% exact, 76.8\% coarsened
(Table~\ref{tab:longitudinal-history}). The models reach the ceiling, but only because
the ceiling \emph{is} the copy rate. This is a large gain over the no-history condition
($+$20--24 exact), but the mechanism is copying, not inference. Without history, both
models hover around 32--35\% exact---close to where the profile-only condition landed.
Supplying the person's earlier answer jumps accuracy to 55.9\%, but only because 55.9\%
of people give the same answer again. The models do not identify who will change.

\begin{table}[t]
\centering
\caption{Point-prediction results. ``No history~1'' is the balanced primary comparator;
``No history~2'' is the second independent run.}
\label{tab:longitudinal-history}
\scriptsize
\setlength{\tabcolsep}{3.5pt}
\resizebox{\linewidth}{!}{%
\begin{tabular}{llrrrr}
\toprule
Actor & Metric & History & No history 1 & No history 2 & Paired difference \\
\midrule
Claude Opus 5 & Exact & 55.9 & 35.3 & 34.7 &
$+20.7 \pm 2.6$ \\
Claude Opus 5 & Coarsened & 76.8 & 65.5 & 65.2 &
$+11.3 \pm 2.2$ \\
GPT-5.6 Sol & Exact & 55.9 & 32.4 & 31.8 &
$+23.5 \pm 2.5$ \\
GPT-5.6 Sol & Coarsened & 76.8 & 64.4 & 63.7 &
$+12.4 \pm 2.1$ \\
\bottomrule
\end{tabular}
}
\end{table}

\paragraph{Axis-level interpretation.}
The gain is real but misleading. A fidelity score would report ``history helps a lot''
without revealing that the help comes from answer persistence, not from the model
understanding who will change. Generalization is bypassed rather than tested---the
model does not need to infer the right population because it simply parrots the
individual's prior answer.

\FloatBarrier

\subsection{Realization axis: four probes of how models produce behavior}
\label{app:probabilistic}

The previous section showed that when models pick a single answer, they just copy. This
section probes realization from four angles: probabilistic predictions, elicited versus
empirical distributions, where repeat variation comes from, and distributional rigidity.

% --- Probe 1: probabilistic predictions ---

\paragraph{Probe 1: can the model express calibrated uncertainty?}

Instead of picking one answer, we ask the model to assign probabilities to every
response option. With the person's prior answers, both actors produce better-calibrated
distributions (Table~\ref{tab:longitudinal-probabilistic}): Brier scores drop by about
$0.19$; log loss drops by about $0.48$.

\begin{table}[t]
\centering
\caption{Probabilistic predictions against held-out Wave 4. Lower Brier and log loss
are better; higher entropy means the model is less certain.}
\label{tab:longitudinal-probabilistic}
\small
\setlength{\tabcolsep}{5pt}
\begin{tabular}{llrrrr}
\toprule
Actor & Input & Brier & Log loss & Entropy (bits) \\
\midrule
Claude Opus 5 & Profile only & 0.792 & 1.634 & 2.322 \\
Claude Opus 5 & + target history & 0.594 & 1.159 & 1.822 \\
GPT-5.6 Sol & Profile only & 0.793 & 1.654 & 2.283 \\
GPT-5.6 Sol & + target history & 0.605 & 1.178 & 1.603 \\
\bottomrule
\end{tabular}
\end{table}

For questions where many people change their answer between waves, the models assign
higher entropy. The correlation is moderate (Spearman $\rho \approx 0.63$ for both
actors across 78 item-by-prior-answer groups): the models know \emph{which questions}
are unstable, even though they cannot tell \emph{which individuals} will change.

% --- Probe 2: elicited versus empirical distributions ---

\paragraph{Probe 2: does asking for probabilities match observed behavior?}
\label{app:elicited}

There are two ways to measure the model's distribution over answers: ask it to state
probabilities in a single call (\emph{elicited}), or run the same prompt 100 times and
count which answers appear (\emph{empirical}). If they agreed, we could skip the
expensive repeated runs. They do not.

We run each input 100 times per participant for GPT-5.6~Sol (the only full-cohort
actor; a 32-person Claude pilot provides a cross-model check). Profile-only behavior
varies but is concentrated: the modal answer accounts for 83.7\% of runs. With history,
the model gives the same answer on every single run---zero variation---copying even more
rigidly than the one-shot predictions.

\begin{table}[t]
\centering
\caption{Elicited versus empirical distributions in the 224-person primary cohort.
JSD is Jensen--Shannon divergence. Negative entropy difference means the elicited
distribution is more diffuse than the observed behavior.}
\label{tab:elicited-versus-empirical}
\small
\setlength{\tabcolsep}{5pt}
\begin{tabular}{lrrrr}
\toprule
Input arm & Cells & Mean JSD & Modal agreement & Empirical $-$ elicited entropy \\
\midrule
Profile only & 3,584 & 0.390 & 68.6\% & $-1.809$ bits \\
+ target history & 3,584 & 0.231 & 100.0\% & $-1.603$ bits \\
\bottomrule
\end{tabular}
\end{table}

The elicited distributions are consistently more diffuse than the observed categorical
answers (Table~\ref{tab:elicited-versus-empirical}): the model \emph{says} it is
uncertain but \emph{acts} more decisively. A likely explanation is that when stating
probabilities explicitly, the model hedges---spreading mass across options to avoid
being confidently wrong---whereas when sampling an answer it simply commits.

% --- Probe 3: where does repeat variation come from? ---

\paragraph{Probe 3: is variation driven by the persona or the question?}
\label{app:variation}

When the model gives different answers across 100 runs, is that because different
personas trigger different behavior, or because some questions are inherently harder to
pin down? We decompose the variation: question identity accounts for 94.3\%, persona
identity for 1.3\%, and the residual for 4.4\%
(Table~\ref{tab:consistency-decomposition},
Figure~\ref{fig:persona-diagnostics}b). The variation is almost entirely
question-driven: some questions (e.g., flu-vaccine choice) produce different answers
from nearly everyone, while others (e.g., alcohol-benefit judgments) are almost
deterministic. The persona contributes almost nothing. With history, all variation
disappears---every cell has zero entropy.

\begin{table}[t]
\centering
\caption{Decomposition of profile-only consistency across 100 calls per
participant--question cell. The residual combines persona--question interaction with
finite-repeat noise.}
\label{tab:consistency-decomposition}
\small
\setlength{\tabcolsep}{5pt}
\begin{tabular}{lrrrr}
\toprule
Consistency metric & Question & Persona & Residual & Split-half $r$ \\
\midrule
Normalized entropy & 94.3 & 1.3 & 4.4 & 0.940 \\
Pairwise disagreement & 95.2 & 0.9 & 3.9 & 0.954 \\
Modal share & 92.1 & 1.1 & 6.8 & 0.937 \\
\bottomrule
\end{tabular}
\end{table}

% --- Probe 4: distributional rigidity ---

\paragraph{Probe 4: are model predictions more concentrated than human answers?}
\label{app:rigidity}

Alignment training might suppress response diversity, producing narrower marginal
distributions than the human population. It does not happen here: the model's marginal
distribution closely matches the human Wave~4 distribution (total-variation distance
0.063, entropy gap $+$0.001). But this is a side effect of copying---because both actors
reproduce every Wave~1--3 answer, their aggregate distribution \emph{is} the Wave~1--3
distribution, which happens to be close to Wave~4. Rigidity is masked by copying.

% --- Combined interpretation ---

\paragraph{Axis-level interpretation.}
These four probes paint a consistent picture. Point predictions are dominated by
copying, but probabilistic predictions reveal that the models do carry real
item-level uncertainty. That stated uncertainty, however, does not match the models'
actual behavior across repeated calls---the model says one thing and does another.
The variation that does appear is driven by the question, not the persona. And the
expected distributional rigidity does not show up, but only because copying
coincidentally reproduces the right marginal distribution. Each probe tells a different
story; a single fidelity score would blend them all.

\subsection{Measurement axis: judge behavior}
\label{app:measurement}

Can LLM judges tell whether a candidate answer matches the person's actual Wave~4
response? We evaluate three judge families, each scoring frozen source-blind bundles
twice, against the held-out Wave~4 answers.

% [CR] removed "worse than flipping a coin" (BA >= 50% contradicts it)
\paragraph{A note on balanced accuracy.}
Because exact matches are the minority class (41.2\% of cells), raw accuracy would be
misleading---a judge that always says ``no match'' would score 58.8\%. We therefore
report \emph{balanced accuracy} (BA), which averages the hit rate on actual matches
(sensitivity) and the hit rate on actual mismatches (specificity). A truly random
classifier would score 50\% BA regardless of class balance. But the judges here are not
random: they achieve $\sim$50\% BA by almost always predicting ``no match''---very high
specificity, near-zero sensitivity. They therefore miss nearly every true match, even
though their balanced accuracy sits at the chance floor.

\begin{figure}[H]
\centering
\includegraphics[width=\linewidth]{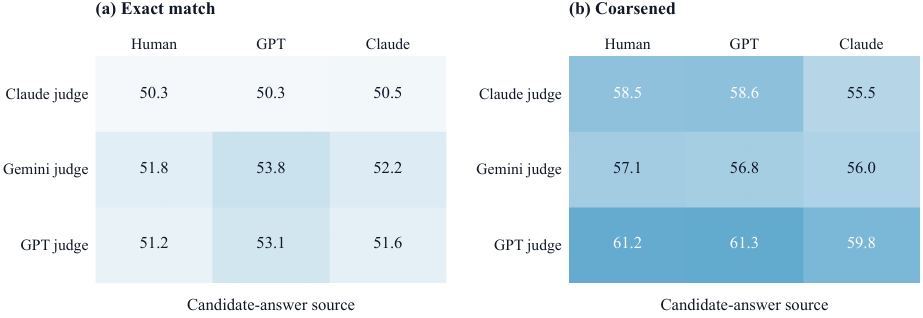}
\caption{Judge balanced accuracy averaged over two repeats. Exact decisions are near
the 50\% BA floor; coarsened decisions retain modest signal. Full per-repeat breakdowns
appear in
Tables~\ref{tab:longitudinal-judge-exact-full}--\ref{tab:longitudinal-judge-reliability}.}
\label{fig:longitudinal-judge-validity}
\end{figure}

\paragraph{Exact-match judgments are uninformative.}
Figure~\ref{fig:longitudinal-judge-validity} and
Table~\ref{tab:judge-diagnostic-summary} report the results. Exact BA ranges from 50.3
to 52.4\%---near the 50\% floor. The underlying scores do retain weak ranking
information (ROC-AUC 56.1--56.7\%), meaning the continuous scores are not entirely
noise, but the registered 0.50 decision threshold turns nearly everything into a
``no match'' verdict. We do not retune the threshold after observing this.

\begin{table}[t]
\centering
\caption{Repeat-averaged source-blind judge scores. BA uses the registered 0.50
threshold; ROC-AUC evaluates ranking without assuming calibrated probabilities.}
\label{tab:judge-diagnostic-summary}
\small
\setlength{\tabcolsep}{5pt}
\begin{tabular}{lrrrr}
\toprule
Judge & Exact BA & Exact ROC-AUC & Coarsened BA & Coarsened ROC-AUC \\
\midrule
Claude & $50.3 \pm 0.4$ & 56.6 & $55.8 \pm 1.9$ & 58.0 \\
Gemini & $52.4 \pm 0.6$ & 56.7 & $57.7 \pm 1.1$ & 61.4 \\
GPT & $51.9 \pm 0.5$ & 56.1 & $61.0 \pm 1.4$ & 63.2 \\
\bottomrule
\end{tabular}
\end{table}

\paragraph{Coarsening helps, but only modestly.}
Coarsened BA rises to 55.8--61.0\%. The gain comes from judges correctly identifying
same-direction answers as matches, even when the exact intensity differs. But judges
also accept some genuine direction changes as matches, limiting the improvement.

\paragraph{Judges are repeatable but not accurate.}
Exact decisions agree on 94.9--100\% of cells across repeated runs
(Table~\ref{tab:longitudinal-judge-reliability}). This high repeatability might look
reassuring, but it just means the judges are consistently wrong in the same way. A
reliable instrument that does not track the truth is reliable but not valid---and that
distinction is exactly what the measurement axis is about.

% [CR] NEW: self-preference check from existing tables (Reviewer RmaT)
\paragraph{Self-preference.}
Actors and judges share model families, and self-preference is documented for LLM
judges \citep{wataoka2024self,panickssery2024evaluators}. The source-blind design lets
us check for it without new runs: a self-preferring judge should accept \emph{wrong}
answers from its own family more readily. Table~\ref{tab:selfpref} reports the
false-positive rate ($100 -$ specificity) of coarsened decisions. All three judges are
more lenient toward model candidates than toward the person's own earlier answers.
Beyond that, the third-party Gemini judge treats Claude and GPT candidates alike
($+0.8$ points), and the GPT judge shows no lift for its own family ($-1.8$). The Claude
judge accepts wrong Claude answers about 10 points more often than wrong GPT answers
($48.4$ vs.\ $38.1$), and its exact-match decisions point the same way ($3.2$ vs.\
$0.8$). Because the mismatched cells differ in composition across sources, this is
suggestive rather than a controlled test; a clean test would use a judge family that
never acts.

\begin{table}[H]
\centering
\caption{False-positive rate (\%) of coarsened judge decisions by candidate source,
averaged over two repeats; derived from the per-repeat specificities in
Tables~\ref{tab:longitudinal-judge-exact-full}--\ref{tab:longitudinal-judge-reliability}.}
\label{tab:selfpref}
\small
\setlength{\tabcolsep}{5pt}
\begin{tabular}{@{}lccc@{}}
\toprule
Judge & Human W1--3 & GPT & Claude \\
\midrule
Claude Opus 5  & 23.0 & 38.1 & 48.4 \\
Gemini 3.1 Pro & 67.9 & 78.2 & 79.0 \\
GPT-5.6 Sol    & 52.5 & 64.1 & 65.9 \\
\bottomrule
\end{tabular}
\end{table}

% [CR] added self-preference sentence
\paragraph{Axis-level interpretation.}
The judges illustrate a clean separation between reliability and validity. They are
highly consistent (94.9--100\% agreement across repeats) but near-useless for
exact-match detection (BA $\approx$ 50\%). A study that reported only judge-based
fidelity would inherit this near-floor validity as if it were a property of the
simulator. The three judges also disagree on which sources are best
(Figure~\ref{fig:longitudinal-judge-validity}b), and one of them is measurably more
lenient toward its own family, confirming that the measurement term interacts with what
it evaluates.

\begin{table}[t]
\centering
\caption{Full source-blind judge validity for exact match. Each judge--source--repeat row contains 4,096 item labels.}
\label{tab:longitudinal-judge-exact-full}
\scriptsize
\setlength{\tabcolsep}{4pt}
\begin{tabular}{llcrrrr}
\toprule
Judge & Source & Rep. & Bal.\ acc.\ (\%) & Sens.\ (\%) & Spec.\ (\%) \\
\midrule
Claude Opus 5 & Human W1--3 & 1 & 50.3 & 2.2 & 98.4 \\
Claude Opus 5 & Human W1--3 & 2 & 50.3 & 2.2 & 98.4 \\
Claude Opus 5 & GPT & 1 & 50.3 & 1.3 & 99.2 \\
Claude Opus 5 & GPT & 2 & 50.3 & 1.3 & 99.2 \\
Claude Opus 5 & Claude & 1 & 50.5 & 4.1 & 96.8 \\
Claude Opus 5 & Claude & 2 & 50.5 & 4.1 & 96.8 \\
\midrule
Gemini 3.1 Pro & Human W1--3 & 1 & 51.6 & 7.1 & 96.1 \\
Gemini 3.1 Pro & Human W1--3 & 2 & 51.9 & 7.3 & 96.6 \\
Gemini 3.1 Pro & GPT & 1 & 53.9 & 11.7 & 96.1 \\
Gemini 3.1 Pro & GPT & 2 & 53.7 & 11.1 & 96.2 \\
Gemini 3.1 Pro & Claude & 1 & 52.1 & 6.7 & 97.4 \\
Gemini 3.1 Pro & Claude & 2 & 52.4 & 7.8 & 96.9 \\
\midrule
GPT-5.6 Sol & Human W1--3 & 1 & 50.9 & 6.2 & 95.6 \\
GPT-5.6 Sol & Human W1--3 & 2 & 51.5 & 6.3 & 96.7 \\
GPT-5.6 Sol & GPT & 1 & 52.9 & 8.7 & 97.1 \\
GPT-5.6 Sol & GPT & 2 & 53.2 & 9.9 & 96.5 \\
GPT-5.6 Sol & Claude & 1 & 51.8 & 6.2 & 97.3 \\
GPT-5.6 Sol & Claude & 2 & 51.4 & 4.8 & 98.0 \\
\bottomrule
\end{tabular}
\end{table}

\begin{table}[t]
\centering
\caption{Full source-blind judge validity for coarsened match. Each judge--source--repeat row contains 4,096 item labels.}
\label{tab:longitudinal-judge-coarse-full}
\scriptsize
\setlength{\tabcolsep}{4pt}
\begin{tabular}{llcrrrr}
\toprule
Judge & Source & Rep. & Bal.\ acc.\ (\%) & Sens.\ (\%) & Spec.\ (\%) \\
\midrule
Claude Opus 5 & Human W1--3 & 1 & 58.6 & 40.4 & 76.9 \\
Claude Opus 5 & Human W1--3 & 2 & 58.3 & 39.5 & 77.1 \\
Claude Opus 5 & GPT & 1 & 58.9 & 55.7 & 62.2 \\
Claude Opus 5 & GPT & 2 & 58.2 & 54.6 & 61.7 \\
Claude Opus 5 & Claude & 1 & 55.6 & 59.4 & 51.8 \\
Claude Opus 5 & Claude & 2 & 55.4 & 59.3 & 51.5 \\
\midrule
Gemini 3.1 Pro & Human W1--3 & 1 & 57.6 & 82.8 & 32.4 \\
Gemini 3.1 Pro & Human W1--3 & 2 & 56.6 & 81.4 & 31.8 \\
Gemini 3.1 Pro & GPT & 1 & 56.9 & 92.6 & 21.2 \\
Gemini 3.1 Pro & GPT & 2 & 56.8 & 91.0 & 22.5 \\
Gemini 3.1 Pro & Claude & 1 & 55.1 & 90.7 & 19.5 \\
Gemini 3.1 Pro & Claude & 2 & 56.9 & 91.1 & 22.6 \\
\midrule
GPT-5.6 Sol & Human W1--3 & 1 & 60.1 & 73.6 & 46.6 \\
GPT-5.6 Sol & Human W1--3 & 2 & 62.3 & 76.2 & 48.5 \\
GPT-5.6 Sol & GPT & 1 & 61.1 & 86.1 & 36.0 \\
GPT-5.6 Sol & GPT & 2 & 61.4 & 87.0 & 35.9 \\
GPT-5.6 Sol & Claude & 1 & 59.9 & 85.9 & 33.9 \\
GPT-5.6 Sol & Claude & 2 & 59.6 & 85.0 & 34.3 \\
\bottomrule
\end{tabular}
\end{table}

\begin{table}[t]
\centering
\caption{Judge test--retest reliability. Agreement is computed after the preregistered 0.50 threshold; drift is mean absolute probability drift.}
\label{tab:longitudinal-judge-reliability}
\scriptsize
\setlength{\tabcolsep}{4pt}
\begin{tabular}{llrrrr}
\toprule
Judge & Source & Exact agree & Exact drift & Coarse agree & Coarse drift \\
\midrule
Claude Opus 5 & Human W1--3 & 100.0 & 0.009 & 93.2 & 0.021 \\
Claude Opus 5 & GPT & 100.0 & 0.008 & 92.5 & 0.022 \\
Claude Opus 5 & Claude & 100.0 & 0.008 & 94.3 & 0.022 \\
\midrule
Gemini 3.1 Pro & Human W1--3 & 97.9 & 0.058 & 79.8 & 0.095 \\
Gemini 3.1 Pro & GPT & 98.3 & 0.048 & 85.7 & 0.085 \\
Gemini 3.1 Pro & Claude & 97.9 & 0.050 & 85.5 & 0.083 \\
\midrule
GPT-5.6 Sol & Human W1--3 & 94.9 & 0.059 & 82.0 & 0.081 \\
GPT-5.6 Sol & GPT & 96.8 & 0.044 & 87.5 & 0.066 \\
GPT-5.6 Sol & Claude & 96.9 & 0.043 & 86.2 & 0.066 \\
\bottomrule
\end{tabular}
\end{table}

\FloatBarrier

% [CR] summary scoped to the axes the study isolates
\subsection{Summary: axes move independently}
\label{app:summary}

The study supports the decomposition's central claim for the axes it isolates:
interventions that target different axes produce findings that move in different
directions, and a single aggregate score would merge them without revealing which axis
is responsible.

\paragraph{Representation axis (\S\ref{app:representation}).}
The compact persona $z$ fails for individual prediction: it adds no net predictive value
beyond a question-only baseline ($+1.0 \pm 1.5$). The model responds to $z$---it changes
35.8\% of answers---but responsiveness is not accuracy. This is a representation
failure: $z$ does not carry enough individual-level signal for this task. Any downstream
fidelity number inherits this limitation. At the population level, by contrast, the
profile lowers distributional divergence on 15 of 16 items.

\paragraph{Adding history and realization (\S\ref{app:history}--\S\ref{app:rigidity}).}
Enriching $z$ with the person's own prior answers raises accuracy by 20--24 points, but
the mechanism is copying (100\% copy rate), not inference about individual change.
Probabilistic predictions improve with history, and their entropy tracks aggregate
human instability ($\rho \approx 0.63$), showing that the model captures \emph{which
items} are unstable even though it cannot identify \emph{which individuals} will change.
Across 100 repeated calls, behavioral variation is 94.3\% question-driven and only 1.3\%
persona-driven. The expected distributional rigidity does not appear, but only because
copying reproduces the Wave 1--3 distribution.

\paragraph{Measurement axis (\S\ref{app:measurement}).}
Judges are highly repeatable (94.9--100\% exact agreement) but near-chance accurate
(exact BA $\approx$ 50--53\%). Reliability and validity are separable---and separated. A
fidelity score that trusts the judge's output inherits near-chance validity as if it
were a simulator property. Different judges rank sources differently, and the Claude
judge favors its own family, confirming that the measurement term is not neutral.

% [CR] relabelled: 55.9% reflects within-person change, not sampling
\paragraph{Task ceiling and sampling (\S\ref{app:coverage}).}
Human answers are themselves 55.9\% stable across waves. This persistence rate bounds
any predictor; it reflects how much people change their own answers, not any model or
the size of the sample. Sampling and coverage are handled by design---a balanced cohort
of 32 strata and participant-clustered inference---which establishes coverage of the
registered cohort, not of the population.

\paragraph{The axes do not reduce to one number.}
A single fidelity score for this study would merge the representation failure, the
copying-driven history gain, the judge's near-chance validity, and the task's intrinsic
instability into one number. That number could be low (because the compact persona
fails) or high (because history copying matches the persistence rate) depending on which
experiment is reported---and neither would tell you which axis succeeded or failed. This is the
condition the decomposition is designed to prevent: fidelity reported axis by axis makes
clear that the compact persona is uninformative, history helps via copying not inference,
probabilistic uncertainty tracks aggregate instability but not individual change, judges
are reliable but not valid, and the task's ceiling is bounded by human instability. No
single number says all of that.

% [CR] added "isolate the generalization axis" to the list of things not shown
The study does not show that the five-axis decomposition is exhaustive, isolate the
generalization axis, identify individual latent uncertainty, make the balanced cohort
population representative, or validate open-ended and multi-turn persona maintenance.
It also does not license an omnibus fidelity score. The point of the study is
narrower: the decomposition's axes can be probed independently, they yield different
findings, and a scalar score that combines them loses the diagnostic information each
one provides.

\subsection{Example profiles}

Table~\ref{tab:pilot-persona-examples} gives four compact profiles from the 32-person
pilot, spanning the four regions and age bands and both sex-at-birth groups. We omit
identifiers, race, citizenship, free text, and held-out Wave 4 answers.

\begin{table}[H]
\centering
\caption{De-identified examples of tested pilot profiles. Coverage balancing used
region, sex at birth, and age; the remaining fields illustrate within-stratum
variation rather than additional quotas. ``Restraint / discretionary'' gives the
reported frequencies of limiting spending and spending discretionary income.
``Shopper'' is a 1--5 self-similarity scale, from impulsive shopper (1) to
spending-averse (5). Persona labels A--D are presentation-only.}
\label{tab:pilot-persona-examples}
\scriptsize
\setlength{\tabcolsep}{3.2pt}
\resizebox{\linewidth}{!}{%
\begin{tabular}{lllllllr}
\toprule
Persona & Region & Sex & Age & Education & Relationship & Restraint / discretionary & Shopper \\
\midrule
A & Northeast & Male & 18--29 & College/postgrad & Never married & Often / Rarely & 4/5 \\
B & Midwest & Male & 50--64 & College/postgrad & Never married & Rarely / Often & 4/5 \\
C & South & Female & 30--49 & College/postgrad & Married & Sometimes / Sometimes & 4/5 \\
D & West & Female & 65+ & College/postgrad & Divorced & Rarely / Sometimes & 3/5 \\
\bottomrule
\end{tabular}
}
\end{table}

\FloatBarrier
\subsection{Preregistered analyses}

Table~\ref{tab:longitudinal-prediction-audit} keeps actor families separate and records
the confirmatory and secondary analyses. The exact history contrast is the original
confirmatory prediction. Coarsened accuracy, Brier score, entropy, and the value of
the compact persona are preregistered secondary analyses. Rigidity, measurement, and
the two cross-protocol source-period comparisons were registered as descriptive, so we
do not add pass/fail thresholds after observing them. The GPT-4o comparison, the
persona diagnostics of Figure~\ref{fig:persona-diagnostics}, and the self-preference
check (Table~\ref{tab:selfpref}) are post hoc.

\begin{table}[H]
\centering
\caption{Preregistered prediction audit. Accuracy entries are percentage-point
differences; Brier entries are raw score differences.}
\label{tab:longitudinal-prediction-audit}
\scriptsize
\setlength{\tabcolsep}{3.2pt}
\begin{tabularx}{\linewidth}{@{}Y l Y r l@{}}
\toprule
Preregistered prediction & Family & Decision rule & Observed & Outcome \\
\midrule
Compact persona improves source-period exact accuracy & GPT & 95\% CI > 0 & $+1.0 \pm 1.5$ & Not supported \\
Compact persona improves source-period coarsened accuracy & GPT & 95\% CI > 0 & $-1.4 \pm 1.3$ & Not supported \\
History improves exact accuracy & Claude & 95\% CI > 0 & $+20.7 \pm 2.6$ & Supported \\
History improves exact accuracy & GPT & 95\% CI > 0 & $+23.5 \pm 2.5$ & Supported \\
History improves coarsened accuracy & Claude & 95\% CI > 0 & $+11.3 \pm 2.2$ & Supported \\
History improves coarsened accuracy & GPT & 95\% CI > 0 & $+12.4 \pm 2.1$ & Supported \\
History lowers multiclass Brier score & Claude & 95\% CI < 0 & $-0.197 \pm 0.018$ & Supported \\
History lowers multiclass Brier score & GPT & 95\% CI < 0 & $-0.189 \pm 0.022$ & Supported \\
Entropy increases with human transition instability & Claude & Spearman $\rho>0$; no significance claim & $\rho=0.636$, 78 groups & Direction supported \\
Entropy increases with human transition instability & GPT & Spearman $\rho>0$; no significance claim & $\rho=0.625$, 78 groups & Direction supported \\
Point predictions are more concentrated than Wave 4 human answers & Both actors & No threshold; report effect sizes & TV=0.063; entropy gap=+0.001 & Descriptive \\
Judge validity against Wave 4 truth & Judges/sources separate & No threshold; report by judge and source & Exact BA 50.3--53.9\% & Descriptive \\
Judge test--retest reliability & Judges/sources separate & No threshold; report by judge and source & Exact agreement 94.9--100\% & Descriptive \\
\bottomrule
\end{tabularx}
\end{table}

\FloatBarrier

\subsection{API costs}

The total API cost across all branches and extensions is approximately USD~446: USD~87
for the main study, USD~7 for the source-period comparison, USD~9 for the GPT-4o
sensitivity check, and USD~344 for the categorical-repeat extension.

\end{document}